\documentclass{article} %
\PassOptionsToPackage{table}{xcolor} %
\usepackage{iclr2027_conference,times}

\usepackage{amsmath,amsfonts,bm}

\def\eqref#1{equation~\ref{#1}}

\def\1{\bm{1}}

\DeclareMathAlphabet{\mathsfit}{\encodingdefault}{\sfdefault}{m}{sl}
\SetMathAlphabet{\mathsfit}{bold}{\encodingdefault}{\sfdefault}{bx}{n}

\usepackage[russian,english]{babel} 

\usepackage[utf8]{inputenc} %
\usepackage[T1]{fontenc}    %
\usepackage{CJKutf8}        %
\usepackage{hyperref}       %
\usepackage{url}            %
\usepackage{graphicx}       %
\usepackage{bbm}
\usepackage{amsmath}
\usepackage{amsthm}
\usepackage{subcaption}
\usepackage[table]{xcolor}
\newcommand{\rev}[1]{#1}
\newenvironment{revblock}{}{}
\usepackage{algorithm}
\usepackage{algpseudocode}
\usepackage{multirow}
\usepackage{enumitem}
\usepackage{fancyvrb}
\usepackage{booktabs} 
\usepackage[most]{tcolorbox}   %
\usepackage{parskip}
\usepackage{amssymb}%
\usepackage{pifont}%
\usepackage{rotating}
\usepackage{wrapfig}
\usepackage{tikz}
\hypersetup{hidelinks}

\definecolor{gainbg}{HTML}{E8F1FF}
\definecolor{gaintext}{HTML}{1D4ED8}
\definecolor{lossbg}{HTML}{FDECEC}
\definecolor{losstext}{HTML}{DC2626}

\newcommand{\gain}[1]{%
    \kern1pt\raisebox{-0.4ex}{%
        \tikz[baseline=(tag.base)]{
            \node[
                fill=gainbg,
                rounded corners=2pt,
                inner xsep=2pt,
                inner ysep=1pt,
                outer sep=0pt
            ] (tag) {\scriptsize\textcolor{gaintext}{+#1}};
        }%
    }%
}

\newcommand{\loss}[1]{%
    \kern1pt\raisebox{-0.4ex}{%
        \tikz[baseline=(tag.base)]{
            \node[
                fill=lossbg,
                rounded corners=2pt,
                inner xsep=2pt,
                inner ysep=1pt,
                outer sep=0pt
            ] (tag) {\scriptsize\textcolor{losstext}{-#1}};
        }%
    }%
}

\newtheorem{assumption}{Assumption}[section]

\newtheorem{proposition}{Proposition}[section]

\newtheorem{theorem}{Theorem}[section]
\newtheorem{corollary}{Corollary}[theorem]

\newcommand{\squishlist}{
\begin{list}{{{\small{$\bullet$}}}}
{\setlength{\itemsep}{3pt}      \setlength{\parsep}{1pt}
\setlength{\topsep}{1pt}       \setlength{\partopsep}{0pt}
\setlength{\leftmargin}{1em} \setlength{\labelwidth}{1em}
\setlength{\labelsep}{0.5em} } }
\newcommand{\squishend}{  \end{list}  }

\providecommand{\ours}{SurroKV}   %

\newtcolorbox{mybox}{
    colback=gray!10!white,
    colframe=gray!10!white,
    left=1mm,
    top=1mm,
    right=1mm,
    boxsep=0mm,
    width=14cm,  
    before=\par\smallskip\centering,
    after=\par,
    height=1cm
}

\title{Construct Before You Repair: Surrogate Contexts for Non-Prefix KV Cache Reuse}

\author{
Yi Zhong\thanks{Equal contribution.}
~~~~~~~Jinlong Pang\footnotemark[1]
~~~~~~~Cheng-Wei Ching
~~~~~~~Chaeeun Kim
~~~~~~~Rui Zhang \\
~\textbf{Chen Qian}
~~~~~\textbf{Liting Hu}\thanks{Corresponding author.}
\vspace{0.8ex} \\
~University of California, Santa Cruz \\
\texttt{\{yzhong76,jpang14,cqian12,liting\}@ucsc.edu}
}

\iclrfinalcopy %
\begin{document}

\maketitle

\begin{abstract}
Large language model serving increasingly reuses previously computed KV
caches to avoid repeatedly prefilling long or retrieved contexts. While
prefix caching is exact, more flexible reuse requires cached text chunks
to be composed under different future contexts, creating a mismatch
between offline cache construction and online use. Existing approaches
typically encode each chunk in isolation and repair the resulting cache
through online selective recomputation, effectively treating unknown
future context as empty.
We revisit this default and introduce \ours{}, a training-free
\emph{surrogate-context cache construction} method that encodes each reusable chunk
behind a fixed, request-independent surrogate context and stores only the
resulting chunk KV caches. The surrogate is discarded after construction
and never appears at inference time, preserving both cache size and the
online execution path.
Our analysis shows that independent construction introduces substantial
attention-routing mismatch and that surrogate conditioning can reduce
this mismatch without knowing the realized future context. Across
RULER, LongBench, and HELMET on multiple models, \ours{} improves
accuracy by 2.1\%--12.7\% relative to existing methods, most notably under
limited recomputation budgets and longer contexts, with no additional
online latency.
These results
highlight cache construction itself as an important design dimension
for position-independent caching.
\end{abstract}

\section{Introduction}\label{sec:intro}

Large language models (LLMs) integrated with retrieval-augmented
generation (RAG)~\citep{lewis2020retrieval} have become a widely adopted
paradigm for grounding generation in external knowledge. Given a user query, a RAG system
retrieves relevant document chunks from an external corpus and
incorporates them into the model input. As modern applications retrieve more evidence and longer documents,
their growing contexts increase the demands of long-context inference.
The computational burden of long-context RAG is concentrated in the
prefill stage, which processes the input prompt and constructs the
KV cache before autoregressive decoding.
Dense self-attention makes prefill cost grow quadratically with context
length~\citep{vaswani2017attention,kwon2023vllm}, increasing time to
first token (TTFT) as retrieved contexts grow.
This computation is particularly redundant in RAG: the same document
chunks are often retrieved across requests, yet their KV caches are
recomputed whenever the surrounding context or retrieval order changes.

KV cache reuse provides a natural mechanism to avoid repeated
computation. Prefix caching provides exact
reuse for shared
prefixes~\citep{kwon2023vllm,zheng2024sglang}, but this condition is often
not met in RAG,  where retrieved chunks appear under different preceding
contexts and in different orders.
Position-independent caching (PIC) addresses this limitation by precomputing
the KV cache of each chunk and assembling the caches at inference
time~\citep{gim2024promptcache}.
However, simply concatenating independently constructed KV caches results in severe accuracy degradation because of missed cross-chunk context
interactions.
To alleviate this, existing approaches repair the assembled
cache via partial recomputation, selectively recomputing the KV cache
for a subset of context tokens~\citep{yao2025cacheblend,hu2025epic,yang2025kvshare,wang2026prophetkv}.

\begin{figure}[t]
\centering
\includegraphics[width=0.95\textwidth]{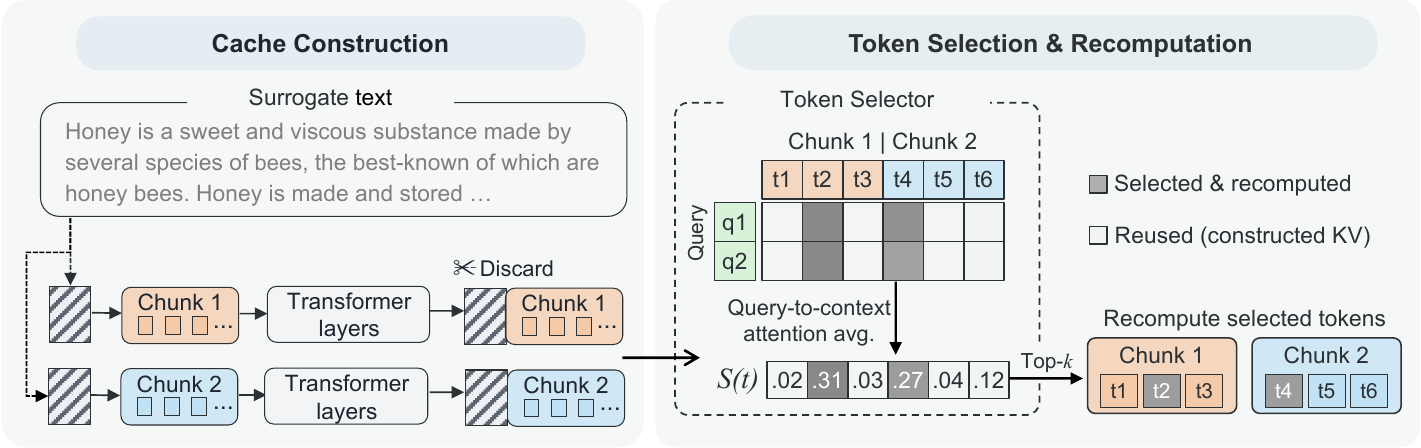}
\vspace{-2mm}
\caption{
Framework overview.
\textbf{Stage I: Offline Cache Construction.}
Each chunk is encoded with a shared surrogate context,
whose KV states are discarded after construction.
\textbf{Stage II: Online Token Selection and Recomputation.}
Query-to-context attention selects the top-$k$ tokens for
recomputation, while the remaining tokens reuse their
surrogate-conditioned KV states.
}
\label{fig:overview}
\end{figure}

Despite these efforts, we identify a common but limiting assumption: reusable chunks are constructed in isolation, effectively treating unknown future context as
empty. This construction choice affects the KV cache of the entire chunk, whereas online partial recomputation can correct only a
small fraction of important tokens under a limited computation budget.
Consequently, many independently constructed caches remain
unchanged during inference, leaving the construction-induced mismatch uncorrected.
Although the marginal impact of unrecomputed tokens may be
limited, these residual errors can accumulate across the context
and ultimately degrade performance.

Motivated by this, we revisit the cache-construction stage and ask:
\emph{how should a reusable cache be constructed when its future context
is unknown?} 
To examine this, we compare independently
constructed caches with full prefill and decompose their attention-output
discrepancy into attention-routing and value-representation errors (defined in Eq.~\ref{eq:reuse-decomposition}).
Figure~\ref{fig:readout} shows that
attention-routing error dominates the mismatch across layers under
independent reuse.
Since attention routing depends directly on the cached keys, this finding indicates that cache construction can affect how future queries attend to reused context. We therefore reconsider isolation as the default and examine a simple alternative: constructing each chunk under a fixed non-empty context. This change alone substantially reduces the routing mismatch without online recomputation, while leaving the value-representation error largely unchanged.

Building on these findings, we propose \ours{}, a simple yet effective
\emph{surrogate-context cache construction} strategy. Our approach comprises two
stages, as shown in Figure~\ref{fig:overview}. During offline cache construction, we prepend a fixed, request-independent surrogate context and retain only the resulting chunk KV cache,
discarding the surrogate KV cache after construction. This allows the
entire reusable chunk cache to be constructed under a non-empty context
without knowing the future request. During online
inference, the retrieved chunk caches are assembled at their realized
positions, and a subset of context tokens is selected for
recomputation using the actual query, while the remaining tokens retain
their surrogate-conditioned KV entries.
Our main contributions are:
\squishlist
    \item We identify offline cache construction as an underexplored
    source of error in position-independent KV cache reuse and illustrate that
    independent construction induces substantial attention-routing
    discrepancy relative to full prefill.

    \item We propose \ours{}, a training-free \emph{surrogate-context cache
    construction} method that constructs reusable chunk caches under a
    fixed, request-independent context while preserving cache size and
    the existing online selective-recomputation pipeline. Our theoretical analysis further shows that a fixed surrogate can capture context effects shared across possible future contexts and reduce construction-induced attention-routing discrepancy.

    \item Extensive experiments are conducted on RULER, LongBench, and HELMET across multiple models and recomputation budgets. Specifically, our method outperforms
    existing cache-reuse baselines, achieving relative gains of
    2.1\%--7.8\% on RULER, 3.8\%--10.5\% on LongBench, and 6.4\%--12.7\% on HELMET at a 10\% recomputation budget.
    The improvements are particularly pronounced under limited recomputation budgets. Moreover, our cache construction benefits existing recomputation strategies without modifying their original procedures.
    
\squishend

\section{Related Work}\label{sec:related_work}

Reusable KV caching raises two complementary questions: how a chunk
cache is constructed offline, and how it is corrected after multiple
cached chunks are assembled at inference time. Existing work on
non-prefix reuse has focused primarily on the latter, whereas our work
revisits the former.

\paragraph{KV cache reuse.}
Prefix caching enables exact reuse for shared
prefixes~\citep{kwon2023vllm,zheng2024sglang,yu2025pensieve}.
Position-independent caching relaxes this constraint by
precomputing reusable chunk caches that can be relocated
at inference time~\citep{gim2024promptcache}.
However, independently constructed caches miss contextual
interactions, motivating online selective recomputation
to reduce reuse error.
Existing methods select tokens based on cache deviation
~\citep{yao2025cacheblend,yang2025kvshare},
chunk boundaries~\citep{hu2025epic},
query-aware attention or sparse-query signals
~\citep{wang2026prophetkv,yan2026qcfuse,zhang2026sparsex},
or learned predictors~\citep{yang2025cacheclip}.
Other approaches combine attention sparsification with
local recomputation~\citep{cao2026samkv}.
In contrast, our work focuses on cache construction
which is complementary to existing methods.

\paragraph{Context-aware and parallel chunk encoding.}
A related line of work studies how separately encoded segments differ
from sequential processing. Parallel Context
Windows~\citep{ratner2023pcw}, APE~\citep{yang2025ape}, and
Block-Attention~\citep{ma2025blockattention} modify how independently
encoded segments are combined or consumed, while prior analyses have
highlighted artifacts caused by missing left context, attention sinks,
and positional mismatch~\citep{xiao2024streamingllm,gu2025sinkemerge,
barbero2025sink}. CacheClip~\citep{yang2025cacheclip} is particularly
related in that it also introduces shared context during offline chunk
encoding. Our setting differs in that the surrogate context is used only
to shape the reusable chunk cache and is discarded after construction;
the stored cache has the same size as conventional chunk caching, and no
additional context or training is required online.

\paragraph{Orthogonal efficiency techniques.}
Other work reduces the cost of long-context inference through KV-cache
eviction~\citep{zhang2023h2o,li2024snapkv,cai2024pyramidkv},
quantization~\citep{liu2024kivi}, or sparse prefill
attention~\citep{jiang2024minference}. These approaches optimize the
amount of cache or attention computation after the context is available,
rather than how reusable chunk caches are constructed. They are therefore
largely orthogonal to our method and can be combined with it.

\section{Background and Motivation}
\label{sec:background}

\subsection{KV Cache and Reuse in RAG}
\label{sec:rag-reuse}

Transformers process each token through query (Q), key (K), and value
(V) representations. Queries interact with the keys of preceding tokens
to determine attention weights, while the corresponding values are
aggregated to form the attention output. During autoregressive inference,
the computed keys and values are stored in the KV cache and reused for
subsequent decoding.

Here, we consider a context-before-query RAG layout, where retrieved chunks
$x_1,\ldots,x_M$ appear before the user query, possibly following an
instruction. To avoid repeated prefill computation, reusable chunk
caches are typically constructed independently and placed at their
realized positions during inference.
However, under full prefill, the cache of a chunk depends on its
preceding context. For a reusable chunk $x$, we denote this realized
preceding context by $p$, which may include the instruction and
previously retrieved chunks.

Let $\operatorname{Cache}(x\mid c)$ denote the KV states of $x$
obtained by prefilling $[c,x]$ and retaining only the states associated
with $x$. Full prefill and independent cache construction therefore
produce
\begin{equation}
    (K_x^{\mathrm{full}},V_x^{\mathrm{full}})
    =\operatorname{Cache}(x\mid p),
    \qquad
    (K_x^{\mathrm{ind}},V_x^{\mathrm{ind}})
    =\operatorname{Cache}(x\mid\emptyset).
    \label{eq:cache-construction}
\end{equation}
Thus, independent caching makes a particular construction choice:
although the realized preceding context is unknown at construction,
the reusable chunk is constructed as if that context were empty.

\subsection{Mismatch under Independent Cache Construction}
\label{sec:independent-mismatch}

We next examine how this construction choice changes the behavior of the
reused cache relative to full prefill.
For the analysis, we consider a single attention head and omit layer and
head indices for clarity. Given a query $q\in\mathbb{R}^{d}$ and
assembled key and value matrices
$K,V\in\mathbb{R}^{n\times d}$, attention is 
{ 
\begin{equation}
    z=\frac{Kq}{\sqrt d},
    \qquad
    a=\operatorname{softmax}(z),
    \qquad
    o=a^\top V.
    \label{eq:attention}
\end{equation}}
To isolate the direct cache-side effect of construction, we compare
independent reuse and full prefill at the same online positions using the
same full-prefill query. Let
$o^{\mathrm{ind}}=(a^{\mathrm{ind}})^\top V^{\mathrm{ind}}$ and
$o^{\mathrm{full}}=(a^{\mathrm{full}})^\top V^{\mathrm{full}}$.
Their difference admits the exact decomposition
{\small
\begin{equation}
    o^{\mathrm{ind}}-o^{\mathrm{full}}
    =
    \underbrace{
        (a^{\mathrm{ind}}-a^{\mathrm{full}})^\top
        V^{\mathrm{ind}}
    }_{\text{Attention routing error}}
    +
    \underbrace{
        (a^{\mathrm{full}})^\top
        (V^{\mathrm{ind}}-V^{\mathrm{full}})
    }_{\text{Value representation error}}.
    \label{eq:reuse-decomposition}
\end{equation}}
The two terms isolate mismatch from attention routing and cached
value representations, respectively. 
We quantify each component by its
squared norm, normalized by the squared norm of the full-prefill
attention output, and aggregate over query tokens, attention heads, and
examples. We report this normalized mean squared error (NMSE) at each
Transformer layer. Since the two components are not generally
orthogonal, their errors need not sum exactly to the overall error.

\begin{wrapfigure}{r}{0.51\linewidth}
\centering
\vspace{-0.20in}
\includegraphics[width=\linewidth]{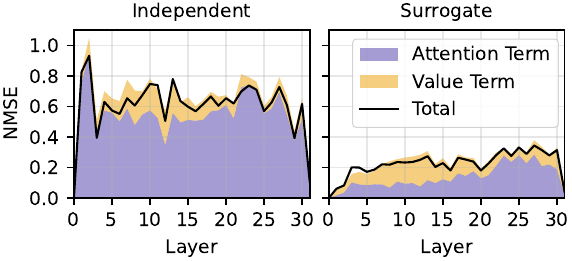}
\vspace{-6mm}
\caption{
\textbf{Layer-wise decomposition of attention output mismatch.}
NMSE of the routing and value errors in Eq.~\ref{eq:reuse-decomposition}
on LongBench (Llama-3.1-8B-Instruct, 8K).
Black curve represents the overall error, including the cross term.
}
\label{fig:readout}
\vspace{-3mm}
\end{wrapfigure}
Figure~\ref{fig:readout} shows that independent cache construction
introduces substantial attention-routing mismatch relative to full
prefill, with routing error dominating across layers. One possible
explanation is the absence of preceding context: when encoded in
isolation, chunk tokens can attend only within the chunk, potentially
concentrating attention on its initial tokens. Prepending a fixed,
non-empty context provides additional tokens to attend to during
offline construction, altering the attention outputs of chunk tokens
and, consequently, their KV representations in subsequent layers.
This offers a simple way to introduce preceding-context conditioning
without knowing the actual future request.

To examine this intuition, we construct chunk caches with a fixed
prefix and evaluate them without online recomputation. As shown in
the right panel of Figure~\ref{fig:readout}, this change substantially
reduces attention-routing error while leaving value-representation
error largely unchanged. These findings indicate that a significant
portion of the routing mismatch can be mitigated during offline
construction, motivating our surrogate-context construction strategy.

\subsection{Understanding Attention Behavior under Cache Reuse}
\label{sec:attention_profiles}

\begin{figure}[t]
\centering
\includegraphics[width=\linewidth]{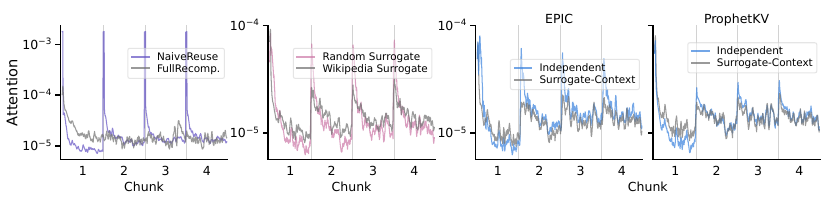}\\[-4mm]   %
\makebox[\linewidth][l]{\hspace*{0.1746\linewidth}\makebox[0pt]{\small (a)}\hspace*{0.2516\linewidth}\makebox[0pt]{\small (b)}\hspace*{0.3590\linewidth}\makebox[0pt]{\small (c)}}
\vspace{-5.5mm}   %
\caption{
\textbf{Query-to-context attention on LongBench HotpotQA}
(Llama-3.1-8B-Instruct, 8K). 
(a) independent reuse and full prefill.
(b) surrogate-conditioned caches with random and Wikipedia surrogates, without recomputation.
(c) independent and surrogate-conditioned caches with 5\% recomputation across two existing token selectors.}
\label{fig:attn}
\end{figure}

To better understand routing mismatch, we examine query-to-context
attention with and without online recomputation in
Figure~\ref{fig:attn}.
Without recomputation, we compare independent reuse, full prefill,
and two surrogate constructions, one using a Wikipedia passage and
one using randomly sampled tokens, to isolate the effect of offline
construction. At a 5\% recomputation budget, we further compare
independent and surrogate-conditioned caches across two token
selectors, EPIC~\citep{hu2025epic} and ProphetKV~\citep{wang2026prophetkv}. Since full prefill captures the actual cross-chunk interactions,
we use its attention profile as a reference: profiles closer to
full prefill suggest reduced routing distortion.

\noindent\textbf{Takeaways.} Figure~\ref{fig:attn} highlights three key observations:
\textbf{1) Independent reuse introduces boundary artifacts.}
Independently constructed caches exhibit sharp attention peaks
at chunk boundaries, consistent with artificial attention sinks.
\textbf{2) Surrogate construction mitigates these artifacts.}
Surrogate conditioning suppresses boundary peaks and produces
attention profiles closer to full prefill, even without recomputation.
\textbf{3) Surrogate construction complements online recomputation.}
Under the same 5\% recomputation budget, this benefit persists
across existing token selectors, demonstrating its compatibility
with different token-selection strategies.

\section{Surrogate-Conditioned KV Cache Reuse Framework}
\label{sec:method}

\subsection{Overview}
\label{sec:method-overview}

The preceding analysis motivates improving reusable KV caches at construction time rather than relying solely on online recomputation. We introduce \ours{}, which integrates offline surrogate conditioning with existing online selective recomputation.
Figure~\ref{fig:overview} presents the two-stage framework. \textbf{Stage I: Offline Cache Construction.} Each reusable chunk is encoded once with a fixed surrogate context placed before it. Only the resulting KV states of the chunk are retained, while the surrogate states are discarded, keeping the stored cache query-independent and the same size as a conventional reusable cache. \textbf{Stage II: Online Token Selection and Recomputation.} Retrieved caches are assembled at their realized positions, after which a small subset of context tokens is selected and recomputed under the actual request. The remaining tokens retain their surrogate-conditioned KV states. Thus, our method improves offline construction without changing the existing online recomputation procedure.

\subsection{Surrogate-Conditioned Cache Construction}
\label{sec:surrogate-construction}

For each reusable chunk $x$, we prepend a fixed surrogate context
$s$ and prefill the sequence $[s,x]$. Following the notation defined in Sec.~\ref{sec:background}, the resulting chunk cache is
\begin{equation}
    (K_x^{\mathrm{sur}}, V_x^{\mathrm{sur}})
    = \operatorname{Cache}(x \mid s).
    \label{eq:surrogate-cache}
\end{equation}
The surrogate is shared across chunks and is independent of future
queries, retrieved neighbors, and chunk ordering. Only the KV states
of $x$ are retained, while those of $s$ are discarded. This allows
each chunk to be constructed once offline and reused across requests.

To support position-independent reuse, we store the cached keys in
canonical chunk-local coordinates by removing the positional offset
introduced by the surrogate. During online inference, the keys are
relocated to their realized positions using the standard RoPE
transformation. Thus, surrogate conditioning requires neither
additional stored KV states nor surrogate processing online.

\subsection{Query-Guided Token Selection}
\label{sec:query-selection}

While surrogate conditioning reduces construction-induced KV-cache
mismatch, its fixed, request-independent context cannot fully capture
interactions with the realized query and the specific combination of
retrieved chunks. To address this residual mismatch, we adopt selective
recomputation~\citep{yao2025cacheblend}
to refine query-relevant context tokens under the actual request
without recomputing the entire context. Specifically, inspired by prior work~\citep{wang2026prophetkv,zhang2024sparsevlm},
we leverage query-to-context attention to further estimate token importance
and select relevant context tokens for online recomputation.

Let $\mathcal X$ and $\mathcal Q$ denote the reusable context tokens
and user-query tokens, respectively. After assembling the retrieved
caches, we process the query and collect its attention to the cached
context. Let $a_{q,t}^{\ell}$ denote the attention weight from query
token $q\in\mathcal Q$ to context token $t\in\mathcal X$ at layer
$\ell$, averaged over attention heads. We define the token importance score as
\vspace{-1mm}
{\small
\begin{equation}
    S(t)
    =
    \frac{1}{L|\mathcal Q|}
    \sum_{\ell=1}^{L}
    \sum_{q\in\mathcal Q}
    a_{q,t}^{\ell}.
    \label{eq:token-score}
\end{equation}}
Given a recomputation ratio $r$, we select the
$k=\lfloor r|\mathcal X|\rfloor$ highest-scoring context tokens:
{ 
\begin{equation}
    \mathcal R
    =
    \operatorname{\textbf{TopK}}_{t\in\mathcal X}
    \bigl(S(t),k\bigr),
    \label{eq:recompute-set}
\end{equation}}
where $\mathcal R$ denotes the recomputation set. We use the same
selected set across all Transformer layers to maintain a consistent
recomputation path. Token scoring requires only processing the query
against the assembled context cache, without fully recomputing the
retrieved context.

\subsection{Online Token Recomputation}
\label{sec:selective-refinement}

Given the selected set $\mathcal R$, we recompute these context
tokens across all Transformer layers using the assembled cache,
while directly reusing the surrogate-conditioned KV states of
unselected tokens. At each layer, the selected tokens incorporate
information from their realized preceding context and produce
updated key and value states, which replace the corresponding
cached entries:
\vspace{-1mm}
{\small
\begin{equation}
    (K_t^\ell,V_t^\ell)
    =
    \begin{cases}
        (K_t^{\ell,\mathrm{rec}},V_t^{\ell,\mathrm{rec}}),
        & t\in\mathcal R,\\
        (K_t^{\ell,\mathrm{sur}},V_t^{\ell,\mathrm{sur}}),
        & t\notin\mathcal R.
    \end{cases}
    \label{eq:cache-refinement}
\end{equation}}
The updated representations of selected tokens are propagated
through subsequent layers, progressively refining their KV states
without recomputing the entire context.

\section{Understanding Surrogate-Context Cache Construction}
\label{sec:theory}

In this section, we further explain why a fixed surrogate can improve
reusable KV states even when the realized future context is unknown.
Our analysis addresses three main questions:
\textbf{a)} what construction effects can be shared across possible
future contexts? [Theorem~\ref{thm:shared-effect}],
\textbf{b)} how offline cache changes affect attention routing at
reuse time? [Theorem~\ref{thm:cache-routing}], and
\textbf{c)} when a particular surrogate improves upon independent
construction? [Theorem~\ref{thm:exact-routing}].
Proofs are provided in Appendix~\ref{app:theory}.

\subsection{Construction Effects and Shared Future Context}
\label{sec:construction-effect}

We first examine how a preceding context changes the representation
of a reusable chunk. Under standard RoPE attention, prepending a
context preserves the relative positions and first-layer
attention logits among chunk tokens, while introducing additional
tokens that they can attend to.
We characterize the first-layer construction effect by separating
the attention allocated to the preceding context from the
representation change it introduces. The resulting attention output
and its change relative to independent construction can be
expressed as
{\small
\begin{equation}
\begin{aligned}
    \textbf{Attention Output:}\quad
    o_i(c)
    &=(1-\rho_i(c))o_i(\emptyset)+\rho_i(c)\mu_i(c),\\
    \textbf{Construction Effect:}\quad
    g_i(c)
    &\triangleq o_i(c)-o_i(\emptyset)
    =\underbrace{\rho_i(c)}_{\text{attention mass}}
     \underbrace{\bigl(\mu_i(c)-o_i(\emptyset)\bigr)}_{\text{representation shift}}.
\end{aligned}
\label{eq:construction-effect}
\end{equation}}

\begin{wrapfigure}{r}{0.525\linewidth}
\centering
\vspace{-0.1in}
\includegraphics[width=\linewidth]{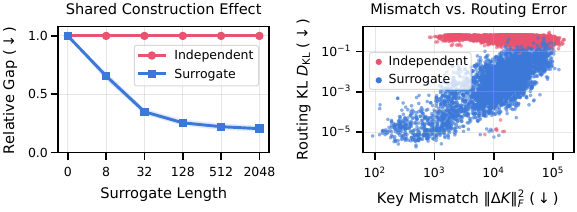}
\vspace{-6mm}
\caption{
\textbf{Empirical analysis of surrogate construction}
on LongBench HotpotQA (Llama-3.1-8B-Instruct, 8K).
\textbf{Left:} Normalized gap to the mean construction effect
over eight preceding contexts (independent construction=1).
\textbf{Right:} Routing KL versus key-cache mismatch for
independent and surrogate-conditioned (1024-token) caches,
with 5{,}000 sampled points per method.
}
\label{fig:theory}
\vspace{-3mm}
\end{wrapfigure}

\vspace{-4mm}
where $\rho_i(c)$ denotes the attention mass assigned by token $i$
to context $c$, and $\mu_i(c)$ its normalized attention-weighted
value representation. The remaining attention mass is distributed
over chunk tokens in the same proportions as under independent construction.
Equation~(\ref{eq:construction-effect}) shows that the construction effect depends on both the attention mass assigned to the preceding context and the representation shift it introduces. Extending a fixed prefix on the left increases its first-layer attention mass, but a larger induced change is not necessarily more accurate. An effective surrogate must produce a correction with an appropriate direction and magnitude; excessive conditioning may instead increase the mismatch.

Since the realized preceding context is unknown during offline
construction, we next characterize and analyze the shared effect that a fixed surrogate should approximate via the following theorem. Appendix~\ref{app:surrogate-properties} provides further analysis of
the preferred conditioning strength and surrogate length.

\vspace{2mm}
\begin{theorem}[\textbf{Future-context effect decomposition}]
\label{thm:shared-effect}
Let $p$ denote the unknown future preceding context that will
be realized at reuse time and
$\bar g_i=\mathbb E_p[g_i(p)]$. For any fixed surrogate $s$,
\begin{equation}
    \mathbb E_p\|g_i(s)-g_i(p)\|_2^2
    =
    \underbrace{
        \mathbb E_p\|g_i(p)-\bar g_i\|_2^2
    }_{\text{future-specific variation}}
    +
    \underbrace{
        \|g_i(s)-\bar g_i\|_2^2
    }_{\text{surrogate gap}}.
    \label{eq:shared-effect}
\end{equation}
\end{theorem}
\vspace{-3mm}
The first term captures variation across future contexts that
no fixed surrogate can eliminate, while the second measures
how closely the surrogate approximates their mean construction
effect. Since independent construction induces no additional
effect, $g_i(\emptyset)=0$, surrogate conditioning reduces the
expected construction-effect mismatch whenever
$\|g_i(s)-\bar g_i\|_2^2<\|\bar g_i\|_2^2$.
Thus, a fixed surrogate can reduce expected mismatch without
predicting the realized preceding context, provided its induced
effect is closer to the mean than independent construction.
Figure~\ref{fig:theory} (left) shows that surrogate construction
reduces the gap to the mean construction effect, with larger
surrogates generally yielding smaller gaps.

\subsection{From Cache Construction to Routing}
\label{sec:cache-to-routing}

The first-layer construction effect in
Equation~(\ref{eq:construction-effect}) changes the attention outputs
of chunk tokens and, consequently, their hidden representations.
Under standard RoPE attention, the first-layer chunk keys and values
remain unchanged in canonical coordinates, but these representation
changes affect the KV states computed at subsequent layers.
After accounting for positional differences, let
$G^\ell(p)=K^\ell(p)-K^\ell(\emptyset)$.
The same decomposition as Theorem~\ref{thm:shared-effect} applies
in key space, separating a shared cache correction from
future-specific variation.

We next establish how these key-cache differences affect attention
routing at reuse time. After placing all caches at their realized
positions, let $z^\bullet=K^\bullet q/\sqrt d$ and
$a^\bullet=\operatorname{softmax}(z^\bullet)$ for
$\bullet\in\{\mathrm{ind},\mathrm{sur},\mathrm{full}\}$,
where $q$ is fixed to its full-prefill value. 

\vspace{2mm}
\begin{theorem}[\textnormal{\textbf{Cache-to-routing bound}}]
\label{thm:cache-routing}
Define routing
discrepancy as
$\mathcal L(z)=D_{\mathrm{KL}}
(a^{\mathrm{full}}\Vert\operatorname{softmax}(z))$. With identical attention masks and realized positions, and
non-reusable keys matching full prefill, the error bound is
$    \mathcal L(z^{\mathrm{sur}})
    \leq
    \frac{\|q\|_2^2}{4d}
    \|K^{\mathrm{sur}}-K^{\mathrm{full}}\|_F^2.$
\end{theorem}

The bound connects offline cache construction to online routing:
reducing key-cache mismatch tightens the upper bound on routing
discrepancy. Under RoPE, this cache distance is preserved when
corresponding keys undergo the same positional relocation.  Figure~\ref{fig:theory} (right)
shows that surrogate-conditioned caches exhibit lower
key-cache mismatch and routing discrepancy than
independently constructed caches.
Whether a particular surrogate actually reduces routing error
is examined below.
\subsection{When Does Surrogate Construction Improve Routing?}
\label{sec:exact-routing}
The previous bound connects key-cache mismatch to routing discrepancy,
but does not establish whether a particular surrogate actually improves
over independent construction. To characterize when such an improvement
occurs, we derive the exact change in routing discrepancy and identify
the condition under which surrogate conditioning reduces routing error.

\vspace{2mm}
\begin{theorem}[\textbf{Exact routing effect}]
\label{thm:exact-routing}
Let
$\Delta z^{\mathrm{sur}}
=z^{\mathrm{sur}}-z^{\mathrm{ind}}$ and routing
discrepancy as
$\mathcal L(z)=D_{\mathrm{KL}}
(a^{\mathrm{full}}\Vert\operatorname{softmax}(z))$.
Then
\vspace{-2mm}
{\small 
\begin{equation}
    \mathcal L(z^{\mathrm{sur}})
    -
    \mathcal L(z^{\mathrm{ind}})
    =
    -
    \underbrace{
        \left\langle
            a^{\mathrm{full}}-a^{\mathrm{ind}},
            \Delta z^{\mathrm{sur}}
        \right\rangle
    }_{A^{\mathrm{sur}}:\ \text{alignment benefit}}
    +
    \underbrace{
        D_{\mathrm{KL}}
        (a^{\mathrm{ind}}\Vert a^{\mathrm{sur}})
    }_{C^{\mathrm{sur}}:\ \text{routing shift}}.
    \label{eq:exact-routing-effect}
\end{equation}}
Hence, surrogate construction improves routing if and only if
$A^{\mathrm{sur}}>C^{\mathrm{sur}}$.
\end{theorem}

The result identifies two competing effects: the surrogate-induced change must align with full-prefill behavior while outweighing the routing shift it introduces. To interpret this benefit, we express it in terms of the full-prefill logit change and the geometry of softmax attention.

\vspace{2mm}
\begin{proposition}[\textbf{Interpreting the alignment benefit}]
\label{prop:full-alignment}
Let
$\Delta z^{\mathrm{full}}
=z^{\mathrm{full}}-z^{\mathrm{ind}}$ and
$\overline H^{\mathrm{full}}
=\int_0^1
H(z^{\mathrm{ind}}+t\Delta z^{\mathrm{full}})\,dt$,
where
$H(z)=\operatorname{diag}(a)-aa^\top$ for
$a=\operatorname{softmax}(z)$. Then
\vspace{-1mm}
\begin{equation}
    A^{\mathrm{sur}}
    =
    (\Delta z^{\mathrm{sur}})^\top
    \overline H^{\mathrm{full}}
    \Delta z^{\mathrm{full}}.
    \label{eq:full-alignment}
\end{equation}
\end{proposition}
\vspace{-3mm}
Since $\overline H^{\mathrm{full}}\succeq0$, this expression measures
alignment in an attention-relevant geometry. Its sign nevertheless
depends on the surrogate-induced direction: an arbitrary surrogate
need not yield a positive alignment benefit.
Importantly, exact recovery of the full-prefill change via surrogate is unnecessary in practice.
A partial correction along the full-prefill direction is sufficient
to reduce routing discrepancy.

\vspace{2mm}
\begin{corollary}[\textbf{Partial full-prefill correction is sufficient}]
\label{cor:partial-full}
If
$\Delta z^{\mathrm{sur}}
=\alpha\Delta z^{\mathrm{full}}$ with $0<\alpha\leq1$, then $    \mathcal L(z^{\mathrm{sur}})
    \leq
    (1-\alpha)\mathcal L(z^{\mathrm{ind}}).$
Thus, any nonzero partial correction along the full-prefill direction
reduces the routing discrepancy whenever the initial discrepancy
is nonzero.
\end{corollary}

\begin{revblock}
\paragraph{Connection to first-token stability.}
Appendix~\ref{app:routing-to-answer} links cache-reuse errors to
generation: under a local Lipschitz assumption,
Proposition~\ref{prop:first-token} provides a sufficient condition for
preserving the first answer token under greedy decoding, namely that its
full-prefill logit margin exceeds twice a bound set by the routing and
value deviations of the actual reuse pass; with the other terms fixed,
lower routing discrepancy cannot increase this bound. We further test
different surrogate texts, including Wikipedia, news, web pages, books,
essays, code, random tokens and a repeated token
(Appendix~\ref{app:surrogate-content}). All tested natural-language
passages yield measured construction-gap
(Theorem~\ref{thm:shared-effect}) and routing-discrepancy
(Theorem~\ref{thm:exact-routing}) ratios below one, whereas random and
repeated tokens exceed one in at least one ratio.
\end{revblock}

\paragraph{Multi-chunk RAG.}
The construction analysis applies separately to each chunk, while
online attention routing is coupled across chunks through a shared softmax. Our routing results therefore can extend to the assembled
context, as detailed in Appendix~\ref{app:multi-chunk}.

\section{Experiments}\label{sec:exp}
\definecolor{avgshade}{gray}{0.90}      %
\definecolor{fullshade}{gray}{0.94}     %
\definecolor{oursshade}{RGB}{228,226,250} %
\definecolor{oursavg}{RGB}{206,202,244}   %
\definecolor{modelshade}{gray}{0.92}    %

\subsection{Experimental Setup}\label{sec:exp:setup}

\paragraph{Base models and benchmarks.}
In this paper, we select three representative LLMs as our base models, including Llama-3.2-3B-Instruct, Llama-3.1-8B-Instruct, and Qwen2.5-14B-Instruct~\citep{grattafiori2024llama3,qwen2024qwen25}.
We evaluate on
\textsc{RULER}~\citep{hsieh2024ruler} and
\textsc{LongBench}~\citep{bai2024longbench},
and on the RAG tasks of HELMET~\citep{yen2025helmet} (Appendix~\ref{app:rag}).
RULER is a synthetic benchmark generated at specified context lengths. We use 8K for the main results and report 16K results, additional
tasks, and detailed configurations in Appendix~\ref{app:results}.

\paragraph{Baselines.}
Several state-of-the-art methods are adopted as our
baselines for performance comparisons:
1) \textsc{Full recomputation} prefills the entire prompt, recomputing all context tokens; 2) \textsc{Naive reuse} does not recompute any context token; 3) \textsc{EPIC}~\citep{hu2025epic} recomputes the first tokens of every chunk; 4) \textsc{CacheBlend}~\citep{yao2025cacheblend} recomputes the tokens with the largest value deviation at the second layer; 5) \textsc{KVShare}~\citep{yang2025kvshare} recomputes the tokens with the largest attention-weighted value deviation; 6) \textsc{ProphetKV}~\citep{wang2026prophetkv} selects tokens by the attention they receive from the user query, averaged over layers and heads.

\paragraph{Implementation.}
We implement all methods in HuggingFace Transformers~\citep{wolf2019huggingface}
using bfloat16 and PyTorch SDPA~\citep{paszke2019pytorch}, without method-specific kernels. All experiments run on NVIDIA L40S GPUs
(48\,GB). We use a fixed, task-independent Wikipedia passage
shared across chunks as the surrogate context, evaluating
\ours{} (512) and \ours{} (1024) with corresponding prefix lengths.
Unless otherwise specified, we use a 10\% recomputation budget,
report official task metrics on a 0--100 scale, and measure latency
as time to first token (TTFT).

\subsection{Main Results}\label{sec:exp:main}

\paragraph{Our method consistently outperforms existing baselines.}
Table~\ref{tab:main} compares all methods on three models under a 10\% recomputation budget. As shown in Table~\ref{tab:main}, our proposed method outperforms all baselines, with gains of 2.1\%--7.8\% on RULER and 3.8\%--10.5\% on LongBench. 
These results support surrogate-context construction over independent construction.

\definecolor{modelshade}{HTML}{F5F7FA}
\definecolor{oursshade}{HTML}{F0F6FF}
\definecolor{avgshade}{HTML}{F7FAFF}
\definecolor{oursavg}{HTML}{E8F1FF}

\colorlet{modelshade}{blue!10}

\newcommand{\avglabel}{%
    \tikz[baseline=(tag.base)]{
        \node[
            fill=gray!15,
            rounded corners=2pt,
            inner xsep=3pt,
            inner ysep=1pt,
            outer sep=0pt
        ] (tag) {\textbf{Avg.}};
    }%
}

\begin{table*}[t]
\centering
\caption{
Performance comparison of different models under a 10\% recomputation budget.
\ours{} ($n$) denotes our method with an $n$-token
surrogate prefix. The best and second-best results
among cache-reuse methods are highlighted in
\textbf{boldface} and \underline{underline}, respectively.
}
\vspace{-2mm}
\label{tab:main}
\resizebox{\textwidth}{!}{%
\setlength{\tabcolsep}{2pt}
\begin{tabular}{
@{}l|
*{6}{w{c}{1.0cm}}
w{c}{1.0cm}|
*{7}{w{c}{1.0cm}}
w{c}{1.0cm}@{}
}
\toprule
& \multicolumn{7}{c}{\textbf{RULER}}
& \multicolumn{8}{c}{\textbf{LongBench}} \\
\cmidrule(lr){2-7}
\cmidrule(lr){9-15}

\textbf{Methods}
& \textbf{MK1} & \textbf{MQ} & \textbf{MV}
& \textbf{QA1} & \textbf{QA2} & \textbf{VT}
& \avglabel
& \textbf{WQA} & \textbf{TQA} & \textbf{HQA}
& \textbf{MQue}
& \multicolumn{1}{c}{\textbf{QMSum}}
& \textbf{PR-en} & \textbf{PR-zh}
& \avglabel \\
\midrule

\rowcolor{modelshade}
\multicolumn{16}{c}{
\textbf{Base model: Llama3.2-3B-Inst.}
} \\
\midrule

FullRecomp.
& 98.6 & 98.7 & 98.1 & 68.4 & 51.0 & 83.7 & 83.1
& 39.7 & 32.8 & 53.6 & 25.1 & 24.4
& 98.0 & 21.5 & 42.2 \\

NaiveReuse
& 33.4 & 32.2 & 23.9 & 15.0 & 14.8 & 21.9 & 23.5
& 18.2 & 35.6 & 10.1 & 4.1 & 16.8
& 3.0 & 3.9 & 13.1 \\

EPIC
& 66.4 & 70.8 & 45.3 & 55.8 & 40.6 & 58.8 & 56.3
& 35.6 & \underline{35.7} & 41.3 & 17.4
& 21.8 & 14.5 & 6.0 & 24.6 \\

CacheBlend
& 71.4 & 76.4 & 61.8 & 58.2 & 41.4 & 71.5 & 63.5
& 34.7 & 33.9 & 44.5 & 18.3 & 21.3
& 33.0 & 8.0 & 27.7 \\

KVShare
& 70.4 & 78.3 & 65.1 & 58.2 & 38.2 & 60.2 & 61.7
& 36.6 & \textbf{36.0} & 44.5 & 19.7
& 21.8 & 25.5 & 11.5 & 27.9 \\

ProphetKV
& 84.8 & 95.5 & 88.2 & 57.4 & 43.2 & 79.2 & 74.7
& 37.7 & 23.9 & 46.3 & 18.2
& 21.8 & 84.0 & \underline{15.0} & 35.3 \\

\midrule

\ours{} (512)
& \underline{94.2} & \textbf{99.0} & \underline{93.0}
& \underline{63.0} & \underline{47.4}
& \underline{82.1} & \underline{79.8}
& \underline{38.2} & 24.7
& \underline{47.7} & \underline{21.7}
& \underline{22.2} & \underline{90.5}
& \textbf{20.0} & \underline{37.9} \\

\ours{} (1024)
& \textbf{94.8} & \underline{98.9} & \textbf{93.8}
& \textbf{64.2} & \textbf{48.6} & \textbf{82.7}
& \textbf{80.5}
& \textbf{40.4} & 24.7
& \textbf{49.1} & \textbf{22.7}
& \textbf{22.4} & \textbf{94.0}
& \textbf{20.0} & \textbf{39.0} \\

\midrule
\rowcolor{modelshade}
\multicolumn{16}{c}{
\textbf{Base model: Llama3.1-8B-Inst.}
} \\
\midrule

FullRecomp.
& 99.8 & 99.8 & 99.6 & 81.4 & 59.0 & 99.9 & 89.9
& 47.7 & 90.8 & 57.8 & 30.4 & 25.4 & 100.0 & 97.0 & 64.1 \\

NaiveReuse
& 51.0 & 37.3 & 31.8 & 47.4 & 31.6 & 66.8 & 44.3
& 32.9 & 77.5 & 36.5 & 17.1 & 20.9 & 8.2 & 9.2 & 28.9 \\

EPIC
& 76.2 & 66.2 & 44.7 & 77.0 & 49.6 & 62.2 & 62.7
& 40.0 & 89.8 & 47.1 & 22.6 & 23.2 & 43.0 & 41.2 & 43.8 \\

CacheBlend
& 78.2 & 73.9 & 51.1 & 76.6 & 48.4 & 68.9 & 66.2
& 42.7 & \underline{90.7} & 46.3 & 24.7
& \underline{23.4} & 49.5 & 64.0 & 48.8 \\

KVShare
& 79.0 & 74.2 & 52.4 & 75.4 & 46.6 & 82.4 & 68.3
& 40.0 & 90.4 & 46.4 & 25.6
& \underline{23.4} & 49.5 & 70.2 & 49.3 \\

ProphetKV
& 96.8 & \underline{96.8} & 92.3 & 78.8 & 53.0
& \textbf{86.3} & 84.0
& 45.2 & 90.0 & 49.6 & \textbf{28.4}
& 23.2 & 87.5 & \underline{94.7} & 59.8 \\

\midrule

\ours{} (512)
& \underline{98.2} & \textbf{98.2} & \textbf{97.1}
& \textbf{80.6} & \textbf{54.4} & \textbf{86.3}
& \textbf{85.8}
& \underline{46.0} & 89.4 & \underline{52.1}
& 26.3 & 23.2 & \underline{96.5} & \textbf{95.5}
& \underline{61.3} \\

\ours{} (1024)
& \textbf{98.6} & \textbf{98.2} & \underline{97.0}
& \underline{80.2} & \underline{54.2} & \underline{85.7}
& \underline{85.7}
& \textbf{46.1} & \textbf{91.4} & \textbf{52.9}
& \underline{27.7} & \textbf{23.9}
& \textbf{97.5} & \textbf{95.5}
& \textbf{62.1} \\

\midrule
\rowcolor{modelshade}
\multicolumn{16}{c}{
\textbf{Base model: Qwen2.5-14B-Inst.}
} \\
\midrule

FullRecomp.
& 99.8 & 99.9 & 95.2 & 78.8 & 61.4 & 100.0 & 89.2
& 60.0 & 83.4 & 63.1 & 38.4 & 24.1
& 97.4 & 91.2 & 65.4 \\

NaiveReuse
& 68.2 & 56.1 & 30.4 & 59.4 & 31.0 & 40.6 & 47.6
& 18.5 & 33.2 & 13.9 & 3.8 & 19.3
& 13.0 & 18.4 & 17.2 \\

EPIC
& 76.4 & 83.9 & 38.9 & 73.8 & 50.4 & 21.4 & 57.5
& 43.1 & 71.0 & 53.5 & 30.6 & 22.0
& 23.8 & 17.9 & 37.4 \\

CacheBlend
& 89.4 & 88.4 & 48.9 & 73.8 & 52.6 & 22.2 & 62.6
& 43.9 & 73.5 & 55.0 & 31.8 & 21.9
& 47.2 & 25.2 & 42.6 \\

KVShare
& 88.2 & 87.4 & 48.5 & 74.4 & 50.2 & 51.2 & 66.7
& 38.0 & 68.1 & 49.2 & 29.2 & 21.6
& 52.5 & 29.3 & 41.1 \\

ProphetKV
& 96.6 & 92.2 & 77.9 & \underline{76.4} & 55.2
& \textbf{99.7} & 83.0
& \underline{48.3} & 81.0 & 54.3 & 36.1
& 22.2 & 94.0 & 49.2 & 55.0 \\

\midrule

\ours{} (512)
& \underline{99.2} & \underline{97.3}
& \underline{83.5} & \textbf{78.4} & \underline{59.0}
& 99.4 & \underline{86.1}
& 47.9 & \textbf{85.2} & \textbf{60.2}
& \textbf{38.0} & \textbf{23.4}
& \underline{94.3} & \textbf{59.2}
& \textbf{58.3} \\

\ours{} (1024)
& \textbf{99.8} & \textbf{97.6} & \textbf{85.2}
& \textbf{78.4} & \textbf{59.6}
& \underline{99.6} & \textbf{86.7}
& \textbf{48.9} & \underline{84.1}
& \underline{59.6} & \underline{37.8}
& \underline{23.1} & \textbf{95.8}
& \underline{55.9} & \underline{57.9} \\

\bottomrule
\end{tabular}%
}
\end{table*}

\begin{wraptable}{r}{0.45\linewidth}
    \centering
    \vspace{-0.0in}   %
    \scriptsize
    \caption{Latency (TTFT (s)) Comparison.}
    \vspace{-2mm}
    \resizebox{\linewidth}{!}{
    \begin{tabular}{l|cccc}
        \toprule
        \multicolumn{1}{c}{\multirow{2}{*}{\textbf{Method}}}
        & \multicolumn{3}{c}{\textbf{RULER}}
        & \multirow{2}{*}{\shortstack[c]{\textbf{Long}\\\textbf{Bench}}} \\
        \cmidrule(lr){2-4}
        & \textbf{8K} & \textbf{16K} & \textbf{32K} & \\
        \midrule
        FullRecomp.  & 0.79 & 1.85 & 4.45 & 1.26 \\
        NaiveReuse   & 0.04 & 0.06 & 0.10 & 0.07 \\
        EPIC         & 0.12 & 0.31 & 0.92 & 0.23 \\
        CacheBlend   & 0.18 & 0.43 & 1.21 & 0.31 \\
        KVShare      & 0.28 & 0.89 & 3.14 & 0.59 \\
        ProphetKV    & 0.17 & 0.38 & 1.07 & 0.40 \\
        \midrule
        \ours{}     & 0.17 & 0.38 & 1.07 & 0.40 \\
        \bottomrule
    \end{tabular}}
    \label{tab:ttft}
    \vspace{-2mm}
\end{wraptable}
\paragraph{Efficiency.}
Table~\ref{tab:ttft} reports the average TTFT (s) over examples on Llama-3.1-8B-Instruct, using a 10\% recomputation budget and batch size of 1. We evaluate RULER
at 8K, 16K, and 32K to examine latency across context lengths, alongside LongBench. Offline-constructed caches reside
in GPU memory, and TTFT includes token selection and
recomputation. 
Our method matches ProphetKV in TTFT and is faster than several
baselines, with negligible online overhead.
Moreover, offline construction costs are detailed in Appendix~\ref{app:offline-cost}.

\subsection{Ablation Study}\label{sec:exp:ablation}

\begin{figure}[t]
\centering
\includegraphics[width=0.85\textwidth]{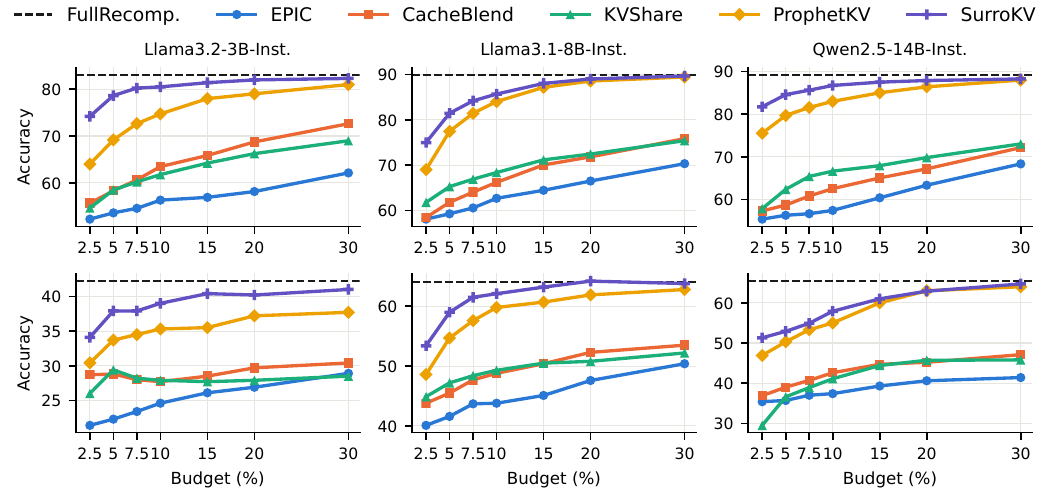}
\vspace{-2ex}
\caption{Average performance comparison across different models and recomputation budgets (\textbf{Top}: RULER; \textbf{Bottom}: LongBench). By default, the surrogate context length is 1024.
}
\label{fig:budget_nonaive}
\end{figure}

\paragraph{Performance under different recomputation budgets.}
Figure~\ref{fig:budget_nonaive} compares all methods across
recomputation budgets from 2.5\% to 30\% on three base models.
Our approach achieves strong performance on both RULER and
LongBench, with particularly pronounced gains at low
recomputation budgets. These results highlight the benefit
of better initial KV caches when online recomputation
is limited. More detailed results are provided in
Appendix~\ref{app:budget}.

\paragraph{Surrogate cache construction benefits recomputation methods.}
Here, we integrate our surrogate construction with four baselines to highlight the broad applicability of our approach.
Table~\ref{tab:selectors_main} shows that surrogate construction yields substantial performance improvements in most evaluated settings. These gains are achieved without modifying their online selection
or recomputation procedures, demonstrating the complementary nature
of our offline construction.
Besides, additional ablations on surrogate prefix length and
chunk size are provided in
Appendices~\ref{app:prefix} and~\ref{app:chunk}.

\begin{revblock}
\paragraph{Comparison with shared-prefix methods.}
APE~\citep{yang2025ape} and CacheClip~\citep{yang2025cacheclip} keep a
short shared prefix online, mainly to suppress repeated attention sinks.
Table~\ref{tab:shared-main} compares them with \ours{}, together with a
variant that retains the same surrogate online. \ours{} achieves higher RULER and LongBench averages than APE and
CacheClip on all three models. At the 10\% budget, retaining the surrogate slightly improves RULER
averages but lowers LongBench averages, while adding 1024 tokens to each
request's KV cache. On Llama-3.1-8B-Instruct, \ours{} also yields lower routing discrepancy
over non-boundary tokens than the CacheClip-style prefix. Full results, including matched-budget CacheClip,
two additional models and an attention-sink diagnosis, are in
Appendices~\ref{app:shared-prefix}--\ref{app:sink}.

\paragraph{Generalization across architectures and serving systems.}
We further evaluate \ours{} on models with standard, sparse, and hybrid
attention and integrate it into SGLang, with Table~\ref{tab:extension-main}
summarizing quality and serving performance. \ours{} consistently outperforms other baselines on the standard-attention Qwen3-8B and the native sparse-attention
MiniCPM4-8B, with larger gains at longer contexts on MiniCPM4-8B. For the
hybrid linear/full-attention Qwen3.5-35B-A3B, adding \ours{} on top of HYPIC
substantially improves LongBench performance. In SGLang serving with
GPU-resident caches, \ours{} substantially reduces time to first token
relative to full recomputation. These results support the applicability of
\ours{} across the evaluated architectures and serving settings; see
Appendices~\ref{app:new-arch}--\ref{app:serving}.
\end{revblock}

\begin{table*}[t]
    \centering
    
    \caption{
    Performance comparison without / with surrogate-based offline
    cache construction (1024-token prefix).
    We evaluate three budgets: 5\%, 10\%, and 15\%. Results are presented as (without surrogate / with surrogate). Subscripts indicate score changes ({\color{gaintext}blue}: gains; {\color{losstext}red}: losses).
    }
    \vspace{-2mm}
    \label{tab:selectors_main}
    \resizebox{\textwidth}{!}{%
    \begin{tabular}{@{}l|ccc@{\hspace{12pt}}|ccc@{}}
        \toprule
        & \multicolumn{3}{c}{\textbf{RULER}}
        & \multicolumn{3}{c}{\textbf{LongBench}} \\
        \cmidrule(lr){2-4}
        \cmidrule(lr){5-7}
        \textbf{Selector}
        & \textbf{5\%} & \textbf{10\%} & \textbf{15\%}
        & \textbf{5\%} & \textbf{10\%} & \textbf{15\%}\\
        \midrule

        EPIC
        & 59.2 / 64.1\gain{4.9}
        & 62.7 / 66.4\gain{3.7}
        & 64.4 / 67.9\gain{3.5}
        & 41.6 / 42.7\gain{1.1}
        & 43.8 / 44.5\gain{0.7}
        & 45.1 / 45.6\gain{0.5} \\

        CacheBlend
        & 61.8 / 68.5\gain{6.7}
        & 66.2 / 70.1\gain{3.9}
        & 70.0 / 71.0\gain{1.0}
        & 45.5 / 46.2\gain{0.7}
        & 48.8 / 48.1\loss{0.7}
        & 50.4 / 49.9\loss{0.5} \\

        KVShare
        & 65.2 / 70.1\gain{4.9}
        & 68.3 / 72.0\gain{3.7}
        & 71.1 / 73.4\gain{2.3}
        & 47.2 / 50.7\gain{3.5}
        & 49.3 / 51.5\gain{2.2}
        & 50.5 / 52.3\gain{1.8} \\

        ProphetKV
        & 77.4 / 81.4\gain{4.0}
        & 84.0 / 85.7\gain{1.7}
        & 87.1 / 88.0\gain{0.9}
        & 54.7 / 59.0\gain{4.3}
        & 59.8 / 62.1\gain{2.3}
        & 60.7 / 63.2\gain{2.5} \\

        \bottomrule
    \end{tabular}%
    }
    \vspace{-2mm}
\end{table*}

\begin{table}[t]
\centering
\small
\caption{\rev{Performance comparison with shared-prefix methods. Results are presented
as (RULER / LongBench) averages. Both \ours{} variants use a 1024-token
surrogate and a 10\% recomputation budget; the retained variant keeps the
surrogate online. CacheClip uses a nominal 15\% budget (approximately 10\%
actual recomputation), while APE performs no recomputation.}}
\label{tab:shared-main}
\setlength{\tabcolsep}{5pt}
\begin{tabular}{@{}lcccc@{}}
\toprule
\textbf{Model} & \textbf{APE} & \textbf{CacheClip} & \textbf{\ours{} (retained)} & \textbf{\ours{}} \\
\midrule
Llama-3.2-3B & 50.4 / 29.5 & 67.7 / 31.5 & 80.6 / 36.1 & 80.5 / 39.0 \\
Llama-3.1-8B & 52.3 / 39.0 & 78.4 / 54.2 & 85.9 / 60.7 & 85.7 / 62.1 \\
Qwen2.5-14B  & 40.1 / 32.6 & 82.1 / 50.8 & 87.0 / 56.8 & 86.7 / 57.9 \\
\bottomrule
\end{tabular}
\end{table}

\begin{table}[!h]
\centering
\small
\caption{\rev{Performance comparison across attention architectures and serving settings, with 10\% recomputation for cache-reuse methods. Results are presented as (RULER 8K /
LongBench): benchmark averages for accuracy and TTFT (s) for serving.
Accuracy baselines are ProphetKV for Qwen3-8B and MiniCPM4-8B, and HYPIC
for Qwen3.5-35B-A3B; the serving baseline is full recomputation.}}
\label{tab:extension-main}
\setlength{\tabcolsep}{4pt}
\begin{tabular}{@{}lllcc@{}}
\toprule
\textbf{Category} & \textbf{Setting} & \textbf{Model} & \textbf{Baseline} & \textbf{\ours{}} \\
\midrule
\multirow{3}{*}{Architecture} & Standard attention & Qwen3-8B & 82.5 / 58.3 & \textbf{86.6} / \textbf{60.4} \\
 & Native sparse attention & MiniCPM4-8B & 71.9 / 49.0 & \textbf{82.3} / \textbf{52.5} \\
 & Hybrid linear/full attention & Qwen3.5-35B-A3B & 37.0 / 16.6 & \textbf{57.4} / \textbf{45.1} \\
\midrule
Serving & SGLang (TTFT (s) $\downarrow$) & Llama-3.1-8B & 0.71 / 1.10 & \textbf{0.17} / \textbf{0.36} \\
\bottomrule
\end{tabular}
\end{table}

\section{Conclusion}\label{sec:conclusion}

In this work, we revisit how reusable KV caches should be constructed when their future context is unknown. Our analysis shows that independent construction introduces substantial mismatch from full prefill, particularly in attention routing. We therefore propose \emph{surrogate-context cache construction}, which constructs each reusable chunk behind a fixed, request-independent context while preserving cache size and the existing online selective-recomputation pipeline. Both our analysis and experiments show that this simple offline modification can substantially improve cache reuse, especially under limited recomputation budgets and longer contexts, without additional online latency. Improvements across different token selectors further demonstrate the compatibility of our construction with existing online methods. These results establish cache construction as an important design dimension for position-independent KV reuse.

\newpage
\subsection*{AI use statement}
In this work, we used generative AI tools to assist with code implementation, translation and drafting of parts of the manuscript, editing for readability, and figure creation. All AI-assisted code, text, and figures were reviewed by the authors. We take responsibility for the final content of this work.

\subsection*{Ethics statement}
This work adheres to the ICLR Code of Ethics. It studies the efficiency of KV cache reuse in LLM inference and uses only publicly available benchmarks and open-weight models. No human subjects, personally identifiable information, or private data are involved.

\subsection*{Reproducibility statement}
Section~\ref{sec:exp:setup} and Appendix~\ref{app:details} describe the models, benchmarks, recomputation budgets, and evaluation protocol. The construction of the surrogate context is specified in Section~\ref{sec:surrogate-construction}. Proofs of all theoretical results are given in Appendix~\ref{app:theory}.

\bibliography{references}
\bibliographystyle{iclr2027_conference}

\newpage
\appendix
\section*{Appendix}

\subsection*{Organization of the Appendix}
The appendix is organized as follows.
\begin{itemize}[leftmargin=*, itemsep=2pt, topsep=4pt]
\item \textbf{Section~\ref{app:results}:} Provides experimental details, additional results, and ablation studies.
\begin{itemize}[label=\textendash, leftmargin=1.2em, labelsep=0.4em, itemsep=1pt, topsep=3pt]
\item \textbf{Section~\ref{app:details}:} Describes benchmark protocols, task selection, and metrics.
\item \textbf{Section~\ref{app:impl}:} Gives the surrogate context used in all experiments.
\item \textbf{Section~\ref{app:long}:} Evaluates RULER performance at 16K.
\item \textbf{Section~\ref{app:more_tasks}:} Reports results on additional LongBench tasks.
\item \textbf{Section~\ref{app:rag}:} Reports results on the RAG tasks of HELMET.
\item \textbf{Section~\ref{app:prefix}:} Studies the effect of surrogate prefix length.
\item \textbf{Section~\ref{app:budget}:} Provides detailed results across recomputation budgets.
\item \textbf{Section~\ref{app:chunk}:} Examines the effect of chunk size on cache reuse.
\item \textbf{Section~\ref{app:attn}:} Analyzes attention profiles across benchmark tasks.
\item \textbf{Section~\ref{app:selectors}:} Evaluates surrogate construction with other token selectors.
\item \textbf{Section~\ref{app:offline-cost}:} Measures offline construction time and GPU memory.
\rev{\item \textbf{Section~\ref{app:shared-prefix}:} Compares with APE and CacheClip.}
\rev{\item \textbf{Section~\ref{app:retain}:} Compares retaining and discarding the surrogate.}
\rev{\item \textbf{Section~\ref{app:sink}:} Analyzes attention sinks.}
\rev{\item \textbf{Section~\ref{app:new-arch}:} Evaluates models with standard, sparse and hybrid attention.}
\rev{\item \textbf{Section~\ref{app:serving}:} Measures serving latency and throughput in SGLang.}
\rev{\item \textbf{Section~\ref{app:surrogate-content}:} Studies surrogate content, theory quantities and first-token stability.}
\end{itemize}
\item \textbf{Section~\ref{app:theory}:} Provides detailed derivations, proofs, and extensions of the theoretical analysis.
\begin{itemize}[label=\textendash, leftmargin=1.2em, labelsep=0.4em, itemsep=1pt, topsep=3pt]
\item \textbf{Section~\ref{app:construction-theory}:} Derives the first-layer effect of surrogate conditioning.
\item \textbf{Section~\ref{app:shared-effect-proof}:} Proves the future-context effect decomposition theorem.
\item \textbf{Section~\ref{app:surrogate-properties}:} Analyzes surrogate direction, strength, and prefix length.
\item \textbf{Section~\ref{app:layerwise-propagation}:} Extends construction effects to deeper layers and reusable KV states.
\item \textbf{Section~\ref{app:cache-routing-proof}:} Proves the bound relating cache mismatch to routing error.
\item \textbf{Section~\ref{app:exact-routing-proof}:} Proves the exact criterion for improved attention routing.
\item \textbf{Section~\ref{app:alignment-proof}:} Characterizes alignment with the full-prefill routing change.
\item \textbf{Section~\ref{app:partial-full-proof}:} Proves that partial full-prefill correction reduces routing error.
\rev{\item \textbf{Section~\ref{app:routing-to-answer}:} Connects routing discrepancy to first-token stability of the generated answer.}
\item \textbf{Section~\ref{app:multi-chunk}:} Extends the theoretical analysis to multi-chunk RAG.
\end{itemize}
\end{itemize}

\section{Experimental Details and Additional Results}\label{app:results}

\subsection{Benchmark Details}
\label{app:details}
We follow the official prompts, generation limits, and
evaluation metrics of RULER~\citep{hsieh2024ruler}
and LongBench~\citep{bai2024longbench}.
Averages over RULER and LongBench in the figures and
tables use the tasks of Table~\ref{tab:main}.

\paragraph{RULER.}
We generate 500 examples per task at 8K and 16K using
each model's tokenizer, with fixed seeds and templates.
Table~\ref{tab:main} reports a selected set of six tasks:
MK1, MQ, MV, QA1, QA2, and VT.
Table~\ref{tab:ruler16k} reports the same six tasks at 16K.
The Avg.\ column is computed over the task columns
reported in each table.
We use the official string-matching metrics:
the fraction of reference strings recovered for the
retrieval tasks, and whether any reference string
is recovered for QA1 and QA2.

\paragraph{LongBench.}
Table~\ref{tab:main} reports seven selected tasks:
2WikiMQA, TriviaQA, HotpotQA, MuSiQue, QMSum,
and PassageRetrieval in English and Chinese.
Additional LongBench tasks are reported
in Table~\ref{tab:ext}. We use the first 200 examples
per task, except MultiFieldQA-en, which contains
150 examples. TREC and LSHT are excluded.
We use F1 for WQA, TQA, HQA, MQue,
MFQA-en, MFQA-zh, Qasper, and NQA;
ROUGE-L for QMSum, DuReader, SAMSum, MultiNews,
VCSUM, and GovReport; accuracy (EM) for PR-en, PR-zh, and PassCnt; and edit similarity for LCC and RepoBench.

\paragraph{HELMET.}
We follow the official HELMET~\citep{yen2025helmet} setup for its four RAG tasks:
NQ, TriviaQA, HotpotQA, and PopQA.
We sample 100 questions per task at 16K and 32K.
Each NQ, TriviaQA, and PopQA question is evaluated with the gold passage
at six depths, and each HotpotQA question with three passage orderings.
This gives 600 examples for NQ, TriviaQA, and PopQA, and 300 for HotpotQA.
We report substring exact match (SubEM).

\subsection{Implementation Details}
\label{app:impl}

\paragraph{Surrogate context.}
The surrogate is a fixed passage of Wikipedia paragraphs from the
HotpotQA distractor validation set~\citep{yang2018hotpotqa}; none of
it overlaps with the evaluated examples.
Table~\ref{tab:surrogate} lists the full text.

\begin{table}[t]
\centering
\small
\caption{The surrogate context used by \ours{} (1024). \ours{} (512) uses its last 512 tokens.}
\label{tab:surrogate}
\begin{tcolorbox}[enhanced, colback=gray!4, colframe=gray!45, boxrule=0.5pt, arc=3pt, left=6pt, right=6pt, top=4pt, bottom=4pt,
  title=\textbf{Surrogate context (1{,}024 tokens)}, halign title=center, coltitle=black, colbacktitle=gray!15, fonttitle=\small, toptitle=2pt, bottomtitle=2pt]
Elliott Lester is an English film and television director, best known for directing the film ``Blitz''. He made his directing debut in 2006 with ``Love Is the Drug'', and his latest film, ``Aftermath'', was released on April 4, 2017. Anthony C. Ferrante is an American film director, producer, and writer, known for directing the ``Sharknado'' series, the 2017 thriller Forgotten Evil and the 2005 ghost story ``Boo'', which was his feature film writing and directing debut. Sayo Yamamoto (\begin{CJK}{UTF8}{min}山本 沙代\end{CJK} ``Yamamoto Sayo''; born April 13, 1977) is a Japanese anime director. She is known for directing the anime series ``Michiko \& Hatchin'' and ``Yuri on Ice'' and the critically acclaimed anime series ``''. After graduating from the College of Art and Design in Tokyo, she began work at Studio Madhouse, where she had her directing debut at age 25. Who's the Man? is a 1993 thriller comedy film, directed by Ted Demme, in his feature film directing debut. The film stars ``Yo! MTV Raps'' hosts Doctor Dré and Ed Lover as its two main protagonists., it features dozens of cameo appearances from some of the top rap/hip-hop acts of the time, including (though not limited to) Busta Rhymes, Bushwick Bill, Guru, Eric B., House of Pain, Ice-T, Kris Kross, Queen Latifah, KRS-One and Run-D.M.C.. This film is also the feature film debut of Terrence Howard. Forbidden Quest () is a 2006 South Korean period drama film about a scholar during the Joseon Dynasty who begins to write erotic novels, and becomes the lover of the King's favorite concubine. Born in Tokyo, Japan, he attended Waseda University but left before graduating due to his involvement in a left-wing theater troupe. He joined P.C.L. (a precursor to Toho) in 1933 and began working as an assistant director to Kajir\=o Yamamoto alongside his longtime friend, acclaimed Japanese filmmaker, Akira Kurosawa. He made his feature film directing debut in 1947 with ``Snow Trail,'' which was written by Kurosawa. ``Snow Trail'' starred Toshir\=o Mifune in his film debut and actress Setsuko Wakayama. It helped establish Taniguchi's reputation for action film. Obsessed\,$|$\,Hungry Horse is a chain of 225 pub-restaurants in England, Wales and Scotland, owned by Greene King Brewery. It was founded in 1995, and promotes itself as offering low cost meals for families and groups. Klenger Burger is an Indonesian restaurant chain based in Jakarta, operated by PT Kinarya Anak Negeri. The restaurant chain served halal hamburgers designed to suit the Indonesian palate. The company sold a variety of burgers, including a 25 cm Raja Klenger (King Klenger) designed to serve seven people. It also sold pizza, grilled and fried duck and chicken, and Indonesian snacks such as rempeyek and emping. VIP's, alternatively written Vip's, is a defunct restaurant chain in the Western United States that operated from 1968 until the late 1980s, based in Salem, Oregon. With more than 50 locations, it was once the largest restaurant chain based in Oregon. It was a Denny's-style restaurant, a type that was commonly known at that time as a ``coffee shop'' but is now more commonly known as a casual dining restaurant. Most restaurants were located near freeways and were open 24 hours. At its peak, the chain had locations in five states: Oregon, Washington, Idaho, Nevada and northern California. Fazoli's is an Italian-American fast casual restaurant chain based out of Lexington, Kentucky. It was founded in 1988 and is now owned by Seed Restaurant Group, Inc. Today, there are more than 200 Fazoli's located nationwide with plans to expand overseas. The restaurant chain specializes in Italian cuisine and dishes. Carl Howard is the company's president and CEO. Greene King is the UK's largest pub retailer and brewer. It is based in Bury St Edmunds, Suffolk, England. The company owns pubs, restaurants and hotels. It is listed on the London Stock Exchange and is a constituent of the FTSE 250 Index. Todai is a restaurant chain based in the United States. As of 2016, the chain had over 19 restaurants in the United States, 7 restaurants in South Korea, one restaurant in Hong Kong, one restaurant in Canada, one restaurant in Indonesia, one restaurant in Singapore and one restaurant in Malaysia. Chefette Restaurants is the largest fast food restaurant chain based in the Caribbean island nation of Barbados. Currently operating throughout the island in 14 locations, Chefette is known for its broasted chicken meals as well as a local cur
\end{tcolorbox}
\end{table}

\subsection{Performance at Extended Context Length}
\label{app:long}

To evaluate our approach in a longer-context setting,
we extend the RULER evaluation to 16K using
Llama-3.1-8B-Instruct and Qwen2.5-14B-Instruct.
As shown in Table~\ref{tab:ruler16k}, \ours{} achieves
the highest average accuracy among cache reuse methods
on both models at a 10\% recomputation budget.

\begin{table}[h]
\centering
\caption{
Performance on RULER at 16K using
Llama-3.1-8B-Instruct and Qwen2.5-14B-Instruct with a 10\% recomputation budget.
\ours{} ($n$) denotes a surrogate prefix of $n$ tokens.
The task set and Avg.\ follow Table~\ref{tab:main}.
The best and second-best results among cache reuse
methods within each model are highlighted in \textbf{boldface}
and \underline{underline}, respectively.
}
\label{tab:ruler16k}
\small
\begin{tabular}{l|cccccc c}
\toprule
\textbf{Methods} & \textbf{MK1} & \textbf{MQ} & \textbf{MV} & \textbf{QA1} & \textbf{QA2} & \textbf{VT} & \avglabel \\
\midrule
\rowcolor{modelshade} \multicolumn{8}{c}{\textbf{Base model: Llama3.1-8B-Inst.}} \\
\midrule
FullRecomp. & 100.0 & 99.9 & 99.1 & 80.4 & 56.0 & 99.7 & 89.2 \\
NaiveReuse & 44.2 & 34.2 & 25.7 & 33.0 & 21.4 & 52.8 & 35.2 \\
EPIC & 66.8 & 61.7 & 38.5 & 73.2 & 40.6 & 50.2 & 55.2 \\
CacheBlend & 67.2 & 68.0 & 46.6 & 73.2 & 42.6 & 58.7 & 59.4 \\
KVShare & 67.8 & 66.6 & 48.2 & 73.4 & 40.8 & 74.2 & 61.8 \\
ProphetKV & 86.2 & 87.4 & 83.9 & 76.8 & 44.4 & 68.5 & 74.5 \\
\midrule
\ours{} (512) & \underline{93.8} & \textbf{96.2} & \underline{92.8} & \textbf{81.0} & \underline{48.4} & \textbf{78.1} & \underline{81.7} \\
\ours{} (1024) & \textbf{94.4} & \underline{96.0} & \textbf{94.2} & \underline{80.4} & \textbf{50.2} & \underline{76.5} & \textbf{81.9} \\
\midrule
\rowcolor{modelshade} \multicolumn{8}{c}{\textbf{Base model: Qwen2.5-14B-Inst.}} \\
\midrule
FullRecomp. & 99.6 & 99.9 & 92.9 & 73.6 & 59.2 & 100.0 & 87.5 \\
NaiveReuse & 55.8 & 43.8 & 28.5 & 33.6 & 21.2 & 28.5 & 35.2 \\
EPIC & 76.6 & 82.0 & 34.4 & 57.0 & 43.0 & 20.4 & 52.2 \\
CacheBlend & 84.6 & 84.7 & 41.1 & 56.6 & 46.2 & 28.4 & 56.9 \\
KVShare & 81.4 & 81.0 & 37.6 & 58.4 & 41.2 & 43.3 & 57.2 \\
ProphetKV & 90.2 & 88.9 & 73.7 & 67.4 & 50.0 & 96.6 & 77.8 \\
\midrule
\ours{} (512) & \underline{97.4} & \underline{96.0} & \underline{83.7} & \underline{69.6} & \underline{53.6} & \underline{97.4} & \underline{82.9} \\
\ours{} (1024) & \textbf{98.2} & \textbf{96.6} & \textbf{86.0} & \textbf{71.8} & \textbf{56.8} & \textbf{97.9} & \textbf{84.5} \\
\bottomrule
\end{tabular}

\end{table}

\subsection{Performance on Additional LongBench Tasks}
\label{app:more_tasks}

We extend our evaluation to additional LongBench tasks
on Llama-3.2-3B-Instruct and Llama-3.1-8B-Instruct.
Table~\ref{tab:ext} reports results at a 10\%
recomputation budget.
\ours{} outperforms all evaluated cache reuse baselines
on Llama-3.2-3B-Instruct and achieves competitive average
performance on Llama-3.1-8B-Instruct.

\begin{table}[h]
\centering
\caption{
Performance on additional LongBench tasks at a 10\%
recomputation budget.
\ours{} ($n$) denotes an $n$-token surrogate prefix.
The best and second-best results among cache reuse
methods are highlighted in \textbf{boldface} and
\underline{underline}, respectively.
}
\label{tab:ext}
\resizebox{\textwidth}{!}{%
\setlength{\tabcolsep}{2pt}%
\begin{tabular}{l|cccccccccccc c}
\toprule
\textbf{Methods} & \textbf{MFQA-en} & \textbf{MFQA-zh} & \textbf{Qasper} & \textbf{NQA} & \textbf{DuReader} & \textbf{SAMSum} & \textbf{PassCnt} & \textbf{LCC} & \textbf{RepoBench} & \textbf{MultiNews} & \textbf{VCSUM} & \textbf{GovReport} & \avglabel \\
\midrule
\rowcolor{modelshade} \multicolumn{14}{c}{\textbf{Base model: Llama3.2-3B-Inst.}} \\
\midrule
FullRecomp. & 50.5 & 54.6 & 40.8 & 25.6 & 36.1 & 5.7 & 3.0 & 26.6 & 26.8 & 25.9 & 15.5 & 33.3 & 28.7 \\
NaiveReuse & 23.1 & 25.3 & 25.8 & 2.2 & 5.4 & \textbf{13.6} & 0.4 & \textbf{26.6} & 17.5 & 23.7 & 6.7 & 14.9 & 15.4 \\
EPIC & 44.6 & 44.1 & 31.5 & 15.9 & 26.0 & \underline{7.7} & 2.2 & 25.7 & 16.4 & \textbf{24.6} & 15.9 & \textbf{30.8} & 23.8 \\
CacheBlend & 44.5 & 44.4 & \underline{35.5} & 18.2 & 26.3 & 7.5 & \textbf{4.2} & \underline{26.0} & 18.1 & \textbf{24.6} & 15.0 & \underline{30.1} & 24.5 \\
KVShare & 45.3 & 44.5 & 34.9 & 18.0 & 27.4 & 7.5 & 3.1 & \underline{26.0} & 20.2 & \textbf{24.6} & 15.3 & 30.0 & 24.7 \\
ProphetKV & 44.3 & 46.0 & 34.5 & \underline{20.4} & 27.9 & 6.7 & 3.5 & \underline{26.0} & \underline{21.6} & \underline{24.3} & 15.6 & \textbf{30.8} & 25.1 \\
\midrule
\ours{} (512) & \underline{47.4} & \underline{49.4} & 34.7 & \textbf{21.5} & \underline{31.7} & 7.0 & 2.0 & 25.4 & 21.3 & 24.1 & \textbf{16.8} & 29.2 & \underline{25.9} \\
\ours{} (1024) & \textbf{48.1} & \textbf{50.5} & \textbf{36.5} & \textbf{21.5} & \textbf{32.7} & 7.0 & \underline{4.0} & 25.4 & \textbf{21.8} & 24.1 & \underline{16.6} & 29.1 & \textbf{26.4} \\
\midrule
\rowcolor{modelshade} \multicolumn{14}{c}{\textbf{Base model: Llama3.1-8B-Inst.}} \\
\midrule
FullRecomp. & 57.1 & 58.0 & 46.1 & 31.5 & 35.9 & 8.6 & 9.1 & 18.4 & 18.4 & 26.9 & 17.2 & 34.5 & 30.1 \\
NaiveReuse & 36.0 & 43.2 & 35.6 & 13.3 & 16.9 & \textbf{31.9} & 2.1 & 17.2 & \textbf{19.4} & \textbf{26.5} & 8.4 & 24.7 & 22.9 \\
EPIC & \textbf{51.8} & \underline{54.6} & 43.8 & 20.0 & 26.3 & \underline{15.5} & 2.5 & 15.6 & 17.2 & \underline{26.4} & 15.7 & 32.0 & \underline{26.8} \\
CacheBlend & 50.2 & 53.1 & 41.6 & 21.4 & 26.1 & 8.8 & \textbf{5.0} & \underline{18.1} & 16.3 & \underline{26.4} & 16.5 & \underline{32.1} & 26.3 \\
KVShare & 50.4 & 52.5 & 43.3 & 22.3 & 25.8 & 9.2 & \underline{3.5} & 17.6 & 17.3 & \underline{26.4} & 16.4 & 31.9 & 26.4 \\
ProphetKV & \textbf{51.8} & 54.2 & \underline{44.1} & \underline{25.2} & 26.5 & 7.7 & \underline{3.5} & \textbf{18.9} & \underline{18.5} & 26.0 & 16.6 & \textbf{32.5} & \textbf{27.1} \\
\midrule
\ours{} (512) & \underline{51.0} & 54.0 & 43.8 & 24.0 & \textbf{29.1} & 7.4 & 2.5 & 15.6 & 15.8 & 26.3 & \underline{16.9} & 31.3 & 26.5 \\
\ours{} (1024) & 50.2 & \textbf{54.8} & \textbf{44.3} & \textbf{25.4} & \underline{28.5} & 7.2 & \underline{3.5} & 15.3 & 14.3 & 26.3 & \textbf{17.6} & 31.3 & 26.6 \\
\bottomrule
\end{tabular}
}
\end{table}

\subsection{Performance on RAG Benchmarks}
\label{app:rag}

We further evaluate our approach on the four RAG tasks of
HELMET~\citep{yen2025helmet} at 16K and 32K.
As shown in Tables~\ref{tab:helmet} and~\ref{tab:helmet20}, \ours{} achieves
the highest average accuracy among cache reuse methods
on all models and context lengths at both 10\% and 20\% recomputation budgets.

\begin{table}[h]
\centering
\caption{
Performance on the RAG tasks of HELMET at 16K and 32K
with a 10\% recomputation budget.
\ours{} ($n$) denotes a surrogate prefix of $n$ tokens.
Avg.\ is the unweighted mean of the four tasks.
The best and second-best results among cache reuse
methods within each model are highlighted in \textbf{boldface}
and \underline{underline}, respectively.
}
\label{tab:helmet}
\resizebox{\textwidth}{!}{%
\begin{tabular}{l|ccccc|ccccc}
\toprule
& \multicolumn{5}{c|}{\textbf{16K}} & \multicolumn{5}{c}{\textbf{32K}} \\
\cmidrule(lr){2-6} \cmidrule(lr){7-11}
\textbf{Methods} & \textbf{NQ} & \textbf{TriviaQA} & \textbf{HotpotQA} & \textbf{PopQA} & \avglabel & \textbf{NQ} & \textbf{TriviaQA} & \textbf{HotpotQA} & \textbf{PopQA} & \avglabel \\
\midrule
\rowcolor{modelshade} \multicolumn{11}{c}{\textbf{Base model: Llama3.2-3B-Inst.}} \\
\midrule
FullRecomp. & 53.0 & 85.5 & 59.3 & 58.7 & 64.1 & 51.0 & 87.8 & 54.7 & 53.8 & 61.8 \\
NaiveReuse & 9.3 & 35.0 & 10.3 & 24.8 & 19.9 & 3.7 & 14.0 & 4.0 & 7.7 & 7.3 \\
EPIC & 44.5 & 75.0 & 41.0 & 25.5 & 46.5 & 31.7 & 64.8 & 27.0 & 23.0 & 36.6 \\
CacheBlend & 46.5 & 77.0 & 42.3 & 27.7 & 48.4 & 39.0 & 72.3 & 34.0 & 24.2 & 42.4 \\
KVShare & 44.5 & 77.0 & \underline{43.0} & 28.3 & 48.2 & 38.5 & 71.2 & 33.0 & 21.2 & 41.0 \\
ProphetKV & \textbf{47.8} & 78.0 & 42.0 & 35.0 & 50.7 & \underline{42.3} & 71.7 & 34.3 & 30.8 & 44.8 \\
\midrule
\ours{} (512) & 45.8 & \underline{81.2} & 41.7 & \underline{40.8} & \underline{52.4} & 40.8 & \underline{72.7} & \underline{39.3} & \underline{36.7} & \underline{47.4} \\
\ours{} (1024) & \underline{47.2} & \textbf{83.8} & \textbf{43.7} & \textbf{43.3} & \textbf{54.5} & \textbf{43.2} & \textbf{77.0} & \textbf{43.7} & \textbf{38.2} & \textbf{50.5} \\
\midrule
\rowcolor{modelshade} \multicolumn{11}{c}{\textbf{Base model: Llama3.1-8B-Inst.}} \\
\midrule
FullRecomp. & 58.8 & 90.0 & 61.3 & 59.0 & 67.3 & 56.3 & 89.3 & 57.3 & 58.3 & 65.3 \\
NaiveReuse & 41.5 & 70.5 & 33.0 & 25.5 & 42.6 & 30.7 & 62.5 & 25.7 & 23.5 & 35.6 \\
EPIC & 48.3 & 82.0 & 50.7 & 31.7 & 53.2 & 45.5 & 77.8 & 42.3 & 22.5 & 47.0 \\
CacheBlend & \textbf{50.7} & 83.7 & 52.3 & 35.3 & 55.5 & 45.7 & 81.0 & 44.0 & 29.0 & 49.9 \\
KVShare & 48.7 & 83.0 & 50.7 & 36.3 & 54.7 & 44.5 & 81.2 & 42.3 & 27.2 & 48.8 \\
ProphetKV & \textbf{50.7} & 85.3 & 48.0 & 41.7 & 56.4 & 47.0 & 82.3 & \underline{48.3} & 34.5 & 53.0 \\
\midrule
\ours{} (512) & \underline{50.5} & \textbf{87.2} & \underline{54.3} & \underline{46.5} & \underline{59.6} & \underline{48.7} & \underline{84.7} & \textbf{51.7} & \underline{39.2} & \underline{56.0} \\
\ours{} (1024) & 50.0 & \underline{87.0} & \textbf{55.3} & \textbf{47.8} & \textbf{60.0} & \textbf{49.7} & \textbf{85.0} & \textbf{51.7} & \textbf{39.3} & \textbf{56.4} \\
\bottomrule
\end{tabular}
}
\end{table}

\begin{table}[h]
\centering
\caption{
Performance on the RAG tasks of HELMET at 16K and 32K
with a 20\% recomputation budget.
\ours{} ($n$) denotes a surrogate prefix of $n$ tokens.
Avg.\ is the unweighted mean of the four tasks.
The best and second-best results among cache reuse
methods within each model are highlighted in \textbf{boldface}
and \underline{underline}, respectively.
}
\label{tab:helmet20}
\resizebox{\textwidth}{!}{%
\begin{tabular}{l|ccccc|ccccc}
\toprule
& \multicolumn{5}{c|}{\textbf{16K}} & \multicolumn{5}{c}{\textbf{32K}} \\
\cmidrule(lr){2-6} \cmidrule(lr){7-11}
\textbf{Methods} & \textbf{NQ} & \textbf{TriviaQA} & \textbf{HotpotQA} & \textbf{PopQA} & \avglabel & \textbf{NQ} & \textbf{TriviaQA} & \textbf{HotpotQA} & \textbf{PopQA} & \avglabel \\
\midrule
\rowcolor{modelshade} \multicolumn{11}{c}{\textbf{Base model: Llama3.2-3B-Inst.}} \\
\midrule
FullRecomp. & 53.0 & 85.5 & 59.3 & 58.7 & 64.1 & 51.0 & 87.8 & 54.7 & 53.8 & 61.8 \\
NaiveReuse & 9.3 & 35.0 & 10.3 & 24.8 & 19.9 & 3.7 & 14.0 & 4.0 & 7.7 & 7.3 \\
EPIC & 44.5 & 80.2 & 44.0 & 30.5 & 49.8 & 37.5 & 72.8 & 36.3 & 27.3 & 43.5 \\
CacheBlend & \textbf{47.8} & 80.0 & 45.0 & 32.3 & 51.3 & 40.0 & 75.0 & 35.3 & 23.2 & 43.4 \\
KVShare & 47.3 & 79.0 & 44.3 & 31.7 & 50.6 & 38.8 & 72.3 & 34.7 & 21.0 & 41.7 \\
ProphetKV & 46.5 & 80.7 & 44.0 & 45.0 & 54.0 & 41.8 & 73.3 & 40.0 & 38.5 & 48.4 \\
\midrule
\ours{} (512) & 47.2 & \textbf{84.2} & \underline{46.7} & \underline{50.2} & \underline{57.0} & \underline{42.3} & \underline{80.7} & \textbf{45.0} & \underline{42.7} & \underline{52.7} \\
\ours{} (1024) & \underline{47.7} & \underline{83.8} & \textbf{48.7} & \textbf{51.0} & \textbf{57.8} & \textbf{43.5} & \textbf{82.5} & \underline{44.3} & \textbf{43.7} & \textbf{53.5} \\
\midrule
\rowcolor{modelshade} \multicolumn{11}{c}{\textbf{Base model: Llama3.1-8B-Inst.}} \\
\midrule
FullRecomp. & 58.8 & 90.0 & 61.3 & 59.0 & 67.3 & 56.3 & 89.3 & 57.3 & 58.3 & 65.3 \\
NaiveReuse & 41.5 & 70.5 & 33.0 & 25.5 & 42.6 & 30.7 & 62.5 & 25.7 & 23.5 & 35.6 \\
EPIC & 48.7 & 84.2 & 53.0 & 37.3 & 55.8 & 46.8 & 80.3 & 48.0 & 27.0 & 50.5 \\
CacheBlend & 51.0 & 84.2 & 53.0 & 37.7 & 56.5 & 46.2 & 84.2 & 48.7 & 32.2 & 52.8 \\
KVShare & 48.8 & 84.2 & 52.0 & 38.2 & 55.8 & 43.0 & 83.2 & 46.0 & 29.8 & 50.5 \\
ProphetKV & \underline{51.5} & 85.7 & 55.0 & 49.5 & 60.4 & 51.0 & 87.0 & 51.0 & 42.2 & 57.8 \\
\midrule
\ours{} (512) & \textbf{52.0} & \underline{87.7} & \underline{57.3} & \underline{53.0} & \underline{62.5} & \textbf{53.2} & \underline{88.8} & \underline{54.0} & \underline{47.8} & \underline{61.0} \\
\ours{} (1024) & \textbf{52.0} & \textbf{88.3} & \textbf{57.7} & \textbf{53.8} & \textbf{63.0} & \underline{52.7} & \textbf{89.3} & \textbf{54.3} & \textbf{49.3} & \textbf{61.4} \\
\bottomrule
\end{tabular}
}
\end{table}

\subsection{Effect of Surrogate Prefix Length}
\label{app:prefix}

\begin{figure}[t]
\centering
\includegraphics[width=\linewidth]{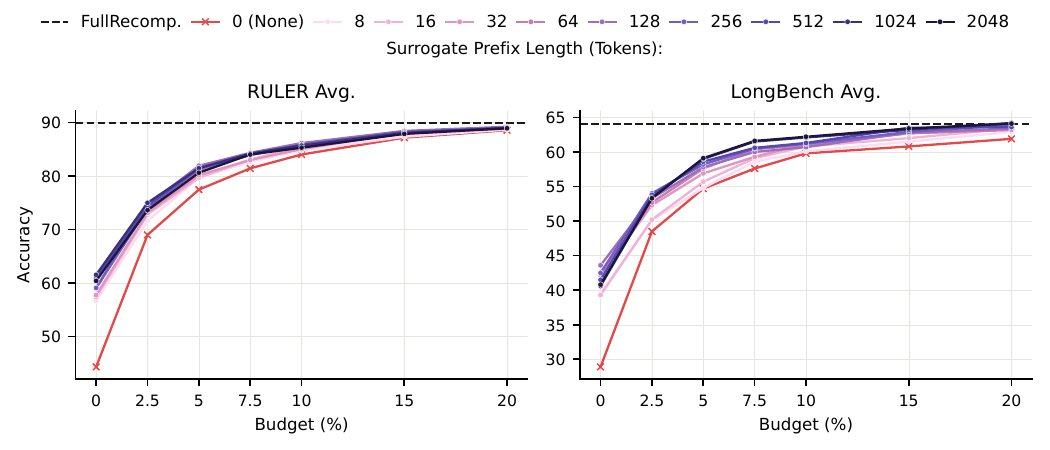}
\caption{
Performance across surrogate prefix lengths and
recomputation budgets on Llama-3.1-8B-Instruct at 8K.
Results are averaged over RULER (left) and LongBench
(right). The red curve denotes independent chunk
construction, and the dashed line denotes full recomputation.
}
\label{fig:prefix}
\end{figure}

We evaluate surrogate prefix lengths ranging from 8 to
2048 tokens across different recomputation budgets on
Llama-3.1-8B-Instruct at 8K.
As shown in Figure~\ref{fig:prefix}, all evaluated
prefix lengths improve upon independent chunk construction.
On RULER, even a short prefix captures a substantial
portion of the improvement, while LongBench generally
benefits from longer prefixes, with gains extending
to approximately 1024 tokens.
Table~\ref{tab:prefix_full} provides the corresponding
numerical results. A prefix length of zero denotes
independent chunk construction without a surrogate context.

\begin{table*}[t]
\centering
\caption{
Detailed results across surrogate prefix lengths and
recomputation budgets on Llama-3.1-8B-Instruct at 8K.
Results correspond to Figure~\ref{fig:prefix}.
A prefix length of zero denotes independent chunk
construction.
}
\label{tab:prefix_full}
\setlength{\aboverulesep}{0pt}\setlength{\belowrulesep}{0pt}\setlength{\extrarowheight}{0.4ex}
\resizebox{\textwidth}{!}{%
\begin{tabular}{l|ccccccc|ccccccc}
\toprule
\textbf{Prefix} & \multicolumn{7}{c|}{\textbf{RULER}}
& \multicolumn{7}{c}{\textbf{LongBench}} \\
\cmidrule(lr){2-8}
\cmidrule(lr){9-15}
\textbf{Length}
& \textbf{0\%} & \textbf{2.5\%} & \textbf{5\%} & \textbf{7.5\%} & \textbf{10\%} & \textbf{15\%} & \textbf{20\%}
& \textbf{0\%} & \textbf{2.5\%} & \textbf{5\%} & \textbf{7.5\%} & \textbf{10\%} & \textbf{15\%} & \textbf{20\%} \\
\midrule
0
& 44.3 & 69.0 & 77.4 & 81.4 & 84.0 & 87.1 & 88.5
& 28.9 & 48.6 & 54.7 & 57.6 & 59.8 & 60.7 & 61.9 \\   %

8
& 56.7 & 71.6 & 79.6 & 82.6 & 84.8 & 87.3 & 88.7
& 39.5 & 50.1 & 54.8 & 58.6 & 60.1 & 61.5 & 62.9 \\

16
& 57.4 & 72.8 & 79.7 & 83.1 & 85.5 & 87.9 & 88.9
& 39.3 & 50.2 & 55.7 & 59.1 & 60.8 & 62.0 & 63.4 \\

32
& 57.7 & 73.1 & 80.1 & 83.0 & 85.0 & 88.2 & 88.9
& 42.1 & 52.3 & 56.9 & 59.3 & 61.2 & 62.7 & 63.2 \\

64
& 59.2 & 74.4 & 81.0 & 84.0 & 85.8 & 88.3 & 89.0
& 42.4 & 52.7 & 57.6 & 60.4 & 61.0 & 62.7 & 63.2 \\

128
& 59.0 & 74.5 & 81.9 & 84.3 & 86.1 & 88.4 & 89.2
& 43.6 & 53.3 & 57.8 & 60.0 & 60.7 & 62.8 & 63.4 \\

256
& 59.1 & 73.9 & 81.3 & 83.9 & 85.8 & 87.9 & 89.1
& 42.5 & 54.0 & 58.2 & 60.5 & 61.2 & 62.9 & 63.9 \\

512
& 60.9 & 74.4 & 81.5 & 84.2 & 85.8 & 88.2 & 88.9
& 41.5 & 53.8 & 58.6 & 60.6 & 61.3 & 63.5 & 63.6 \\

1024
& 61.5 & 75.0 & 81.4 & 84.2 & 85.7 & 88.0 & 89.0
& 40.6 & 53.4 & 59.0 & 61.5 & 62.1 & 63.2 & 64.2 \\

2048
& 60.4 & 73.6 & 80.6 & 84.0 & 85.3 & 87.9 & 88.9
& 40.8 & 53.3 & 59.1 & 61.6 & 62.2 & 63.4 & 64.1 \\
\bottomrule
\end{tabular}%
}
\end{table*}

\subsection{Detailed Results Across Recomputation Budgets}
\label{app:budget}

Table~\ref{tab:budget_full} provides the detailed numerical
results underlying Figure~\ref{fig:budget_nonaive}, reporting
average performance on RULER and LongBench across three models
and different recomputation budgets.
\ours{} ($n$) uses an $n$-token surrogate prefix.
Full recomputation and naive reuse are included as
budget-independent reference points.

\begin{table}[t]
\centering
\caption{
Detailed performance across recomputation budgets
on three models.
Results are reported as average scores on RULER at 8K (left)
and LongBench (right), corresponding to
Figure~\ref{fig:budget_nonaive}.
Columns denote recomputation budgets from 2.5\% to 30\%.
}
\label{tab:budget_full}
\resizebox{\textwidth}{!}{%
\begin{tabular}{l|ccccccc|ccccccc}
\toprule
& \multicolumn{7}{c|}{\textbf{RULER}} & \multicolumn{7}{c}{\textbf{LongBench}} \\
\cmidrule(lr){2-8} \cmidrule(lr){9-15}
\textbf{Methods} & \textbf{2.5\%} & \textbf{5\%} & \textbf{7.5\%} & \textbf{10\%} & \textbf{15\%} & \textbf{20\%} & \textbf{30\%} & \textbf{2.5\%} & \textbf{5\%} & \textbf{7.5\%} & \textbf{10\%} & \textbf{15\%} & \textbf{20\%} & \textbf{30\%} \\
\midrule
\rowcolor{modelshade} \multicolumn{15}{c}{\textbf{Base model: Llama3.2-3B-Inst.}} \\
\midrule
FullRecomp. & 83.1 & 83.1 & 83.1 & 83.1 & 83.1 & 83.1 & 83.1 & 42.2 & 42.2 & 42.2 & 42.2 & 42.2 & 42.2 & 42.2 \\
NaiveReuse & 23.5 & 23.5 & 23.5 & 23.5 & 23.5 & 23.5 & 23.5 & 13.1 & 13.1 & 13.1 & 13.1 & 13.1 & 13.1 & 13.1 \\
EPIC & 52.2 & 53.6 & 54.5 & 56.3 & 56.9 & 58.1 & 62.1 & 21.4 & 22.3 & 23.4 & 24.6 & 26.1 & 26.9 & 28.9 \\
CacheBlend & 55.6 & 58.3 & 60.6 & 63.5 & 65.8 & 68.7 & 72.6 & 28.7 & 28.8 & 28.0 & 27.7 & 28.5 & 29.7 & 30.4 \\
KVShare & 54.6 & 58.5 & 60.2 & 61.7 & 64.2 & 66.2 & 69.0 & 26.0 & 29.4 & 28.2 & 27.9 & 27.7 & 27.9 & 28.5 \\
ProphetKV & 64.0 & 69.2 & 72.6 & 74.7 & 78.0 & 79.0 & 81.0 & 30.4 & 33.7 & 34.5 & 35.3 & 35.5 & 37.2 & 37.7 \\
\midrule
\ours{} (512) & 72.2 & 77.6 & 78.9 & 79.8 & 80.7 & 81.6 & 82.1 & 33.8 & 37.2 & 37.7 & 37.9 & 39.5 & 40.1 & 40.5 \\
\ours{} (1024) & 74.2 & 78.7 & 80.3 & 80.5 & 81.4 & 82.0 & 82.3 & 34.1 & 37.9 & 37.9 & 39.0 & 40.4 & 40.2 & 41.0 \\
\midrule
\rowcolor{modelshade} \multicolumn{15}{c}{\textbf{Base model: Llama3.1-8B-Inst.}} \\
\midrule
FullRecomp. & 89.9 & 89.9 & 89.9 & 89.9 & 89.9 & 89.9 & 89.9 & 64.1 & 64.1 & 64.1 & 64.1 & 64.1 & 64.1 & 64.1 \\
NaiveReuse & 44.3 & 44.3 & 44.3 & 44.3 & 44.3 & 44.3 & 44.3 & 28.9 & 28.9 & 28.9 & 28.9 & 28.9 & 28.9 & 28.9 \\
EPIC & 58.1 & 59.2 & 60.5 & 62.7 & 64.4 & 66.5 & 70.3 & 40.1 & 41.6 & 43.7 & 43.8 & 45.1 & 47.6 & 50.4 \\
CacheBlend & 58.4 & 61.8 & 64.0 & 66.2 & 70.0 & 71.8 & 75.8 & 43.8 & 45.5 & 47.7 & 48.8 & 50.4 & 52.3 & 53.5 \\
KVShare & 61.8 & 65.2 & 66.9 & 68.3 & 71.1 & 72.4 & 75.4 & 44.9 & 47.2 & 48.4 & 49.3 & 50.5 & 50.8 & 52.2 \\
ProphetKV & 69.0 & 77.4 & 81.4 & 84.0 & 87.1 & 88.5 & 89.4 & 48.6 & 54.7 & 57.6 & 59.8 & 60.7 & 61.9 & 62.8 \\
\midrule
\ours{} (512) & 74.4 & 81.5 & 84.2 & 85.8 & 88.2 & 88.9 & 89.6 & 53.8 & 58.6 & 60.6 & 61.3 & 63.5 & 63.6 & 64.1 \\
\ours{} (1024) & 75.0 & 81.4 & 84.2 & 85.7 & 88.0 & 89.0 & 89.7 & 53.4 & 59.0 & 61.5 & 62.1 & 63.2 & 64.2 & 63.8 \\
\midrule
\rowcolor{modelshade} \multicolumn{15}{c}{\textbf{Base model: Qwen2.5-14B-Inst.}} \\
\midrule
FullRecomp. & 89.2 & 89.2 & 89.2 & 89.2 & 89.2 & 89.2 & 89.2 & 65.4 & 65.4 & 65.4 & 65.4 & 65.4 & 65.4 & 65.4 \\
NaiveReuse & 47.6 & 47.6 & 47.6 & 47.6 & 47.6 & 47.6 & 47.6 & 17.2 & 17.2 & 17.2 & 17.2 & 17.2 & 17.2 & 17.2 \\
EPIC & 55.4 & 56.3 & 56.7 & 57.5 & 60.4 & 63.4 & 68.4 & 35.4 & 35.7 & 37.0 & 37.4 & 39.3 & 40.6 & 41.4 \\
CacheBlend & 57.3 & 58.7 & 60.8 & 62.6 & 65.1 & 67.2 & 72.2 & 36.9 & 39.0 & 40.7 & 42.6 & 44.7 & 45.2 & 47.1 \\
KVShare & 57.9 & 62.4 & 65.4 & 66.7 & 67.9 & 69.8 & 73.0 & 29.5 & 36.6 & 38.9 & 41.1 & 44.4 & 45.7 & 45.8 \\
ProphetKV & 75.5 & 79.7 & 81.5 & 83.0 & 85.0 & 86.4 & 88.0 & 46.9 & 50.3 & 53.3 & 55.0 & 60.0 & 63.0 & 64.0 \\
\midrule
\ours{} (512) & 81.8 & 83.8 & 85.1 & 86.1 & 87.1 & 87.5 & 87.8 & 51.6 & 54.0 & 55.9 & 58.3 & 61.7 & 63.0 & 64.4 \\
\ours{} (1024) & 81.7 & 84.6 & 85.6 & 86.7 & 87.5 & 87.9 & 88.2 & 51.3 & 52.9 & 54.9 & 57.9 & 61.0 & 62.9 & 64.7 \\
\bottomrule
\end{tabular}
}
\end{table}

\subsection{Effect of Chunk Size}
\label{app:chunk}

We evaluate chunk sizes of 256, 512, and 1024 tokens
on Llama-3.1-8B-Instruct at 8K.
As shown in Table~\ref{tab:chunk}, performance generally
improves with larger chunks, as independent construction
preserves more context within each chunk.
Surrogate-based construction provides larger gains for
smaller chunks, where the absence of preceding context
causes greater cache mismatch.
For example, at a 10\% recomputation budget,
\ours{} (1024) improves the RULER average over ProphetKV
by 5.7, 1.7, and 1.0 points for chunk sizes of
256, 512, and 1024, respectively.
With 1024-token chunks and a 20\% recomputation budget,
both methods approach full recomputation accuracy.

\begin{table}[h]
\centering
\caption{Chunk size on Llama-3.1-8B-Instruct at 8K. Upper: FullRecomp., NaiveReuse, EPIC, CacheBlend, and KVShare. Lower: ProphetKV and \ours{}, where None denotes no recomputation.}
\label{tab:chunk}
\small
\setlength{\tabcolsep}{3pt}
\resizebox{\textwidth}{!}{%
\begin{tabular}{l c c cccccc cccccc cccccc}
\toprule
 &  &  & \multicolumn{6}{c}{\textbf{EPIC}} & \multicolumn{6}{c}{\textbf{CacheBlend}} & \multicolumn{6}{c}{\textbf{KVShare}} \\
\cmidrule(lr){4-9} \cmidrule(lr){10-15} \cmidrule(lr){16-21}
\textbf{Chunk} & \textbf{Full} & \textbf{Naive} & \textbf{2.5\%} & \textbf{5\%} & \textbf{7.5\%} & \textbf{10\%} & \textbf{15\%} & \textbf{20\%} & \textbf{2.5\%} & \textbf{5\%} & \textbf{7.5\%} & \textbf{10\%} & \textbf{15\%} & \textbf{20\%} & \textbf{2.5\%} & \textbf{5\%} & \textbf{7.5\%} & \textbf{10\%} & \textbf{15\%} & \textbf{20\%} \\
\midrule
\rowcolor{modelshade} \multicolumn{21}{c}{\textbf{RULER}} \\
256 & 90.0 & 35.7 & 53.5 & 52.8 & 54.3 & 55.5 & 57.5 & 60.5 & 52.7 & 54.0 & 56.5 & 59.1 & 63.5 & 66.6 & 47.9 & 56.8 & 60.6 & 63.2 & 66.2 & 67.9 \\
512 & 89.9 & 44.3 & 58.1 & 59.2 & 60.5 & 62.7 & 64.4 & 66.5 & 58.4 & 61.8 & 64.0 & 66.2 & 70.0 & 71.8 & 61.8 & 65.2 & 66.9 & 68.3 & 71.1 & 72.4 \\
1024 & 90.0 & 54.9 & 66.1 & 67.0 & 67.0 & 67.5 & 68.8 & 70.7 & 66.4 & 68.4 & 70.3 & 71.7 & 74.2 & 76.0 & 67.8 & 70.7 & 72.1 & 73.1 & 75.4 & 76.4 \\
\midrule
\rowcolor{modelshade} \multicolumn{21}{c}{\textbf{LongBench}} \\
256 & 64.2 & 23.2 & 34.3 & 35.3 & 36.5 & 37.8 & 38.8 & 40.5 & 38.2 & 41.2 & 42.4 & 43.4 & 45.3 & 46.8 & 35.3 & 42.0 & 44.8 & 45.1 & 46.6 & 46.6 \\
512 & 64.1 & 28.9 & 40.1 & 41.6 & 43.7 & 43.8 & 45.1 & 47.6 & 43.8 & 45.5 & 47.7 & 48.8 & 50.4 & 52.3 & 44.9 & 47.2 & 48.4 & 49.3 & 50.5 & 50.8 \\
1024 & 64.2 & 37.1 & 47.1 & 49.6 & 50.0 & 51.1 & 52.6 & 53.5 & 49.8 & 51.7 & 53.5 & 54.3 & 55.4 & 56.1 & 50.8 & 51.8 & 52.8 & 53.3 & 54.4 & 55.5 \\
\bottomrule
\end{tabular}%
}

\vspace{3mm}
\resizebox{\textwidth}{!}{%
\begin{tabular}{l cccccc ccccccc ccccccc}
\toprule
 & \multicolumn{6}{c}{\textbf{ProphetKV}} & \multicolumn{7}{c}{\textbf{\ours{} (512)}} & \multicolumn{7}{c}{\textbf{\ours{} (1024)}} \\
\cmidrule(lr){2-7} \cmidrule(lr){8-14} \cmidrule(lr){15-21}
\textbf{Chunk} & \textbf{2.5\%} & \textbf{5\%} & \textbf{7.5\%} & \textbf{10\%} & \textbf{15\%} & \textbf{20\%} & \textbf{None} & \textbf{2.5\%} & \textbf{5\%} & \textbf{7.5\%} & \textbf{10\%} & \textbf{15\%} & \textbf{20\%} & \textbf{None} & \textbf{2.5\%} & \textbf{5\%} & \textbf{7.5\%} & \textbf{10\%} & \textbf{15\%} & \textbf{20\%} \\
\midrule
\rowcolor{modelshade} \multicolumn{21}{c}{\textbf{RULER}} \\
256 & 60.3 & 68.3 & 73.8 & 77.3 & 82.3 & 85.2 & 60.1 & 69.4 & 75.9 & 80.4 & 82.1 & 84.6 & 86.6 & 59.5 & 71.0 & 76.7 & 80.6 & 83.0 & 85.0 & 86.7 \\
512 & 69.0 & 77.4 & 81.4 & 84.0 & 87.1 & 88.5 & 60.9 & 74.4 & 81.5 & 84.2 & 85.8 & 88.2 & 88.9 & 61.5 & 75.0 & 81.4 & 84.2 & 85.7 & 88.0 & 89.0 \\
1024 & 77.6 & 83.5 & 86.0 & 87.3 & 88.9 & 89.3 & 65.5 & 79.5 & 85.2 & 87.6 & 88.3 & 88.9 & 89.3 & 66.2 & 79.5 & 85.0 & 87.1 & 88.3 & 89.1 & 89.2 \\
\midrule
\rowcolor{modelshade} \multicolumn{21}{c}{\textbf{LongBench}} \\
256 & 44.5 & 50.8 & 55.5 & 57.2 & 58.9 & 60.8 & 34.8 & 48.1 & 55.4 & 59.1 & 61.4 & 61.5 & 63.3 & 35.4 & 48.8 & 57.2 & 60.3 & 61.6 & 62.7 & 63.3 \\
512 & 48.6 & 54.7 & 57.6 & 59.8 & 60.7 & 61.9 & 41.5 & 53.8 & 58.6 & 60.6 & 61.3 & 63.5 & 63.6 & 40.6 & 53.4 & 59.0 & 61.5 & 62.1 & 63.2 & 64.2 \\
1024 & 54.7 & 57.6 & 60.5 & 61.1 & 62.9 & 63.1 & 47.5 & 57.5 & 60.4 & 61.9 & 62.4 & 63.8 & 64.0 & 47.3 & 57.4 & 60.8 & 61.8 & 62.8 & 63.8 & 63.9 \\
\bottomrule
\end{tabular}%
}

\end{table}

\subsection{Attention Profiles Across Benchmark Tasks}
\label{app:attn}

\begin{figure}[t]
\centering
\includegraphics[width=\linewidth]{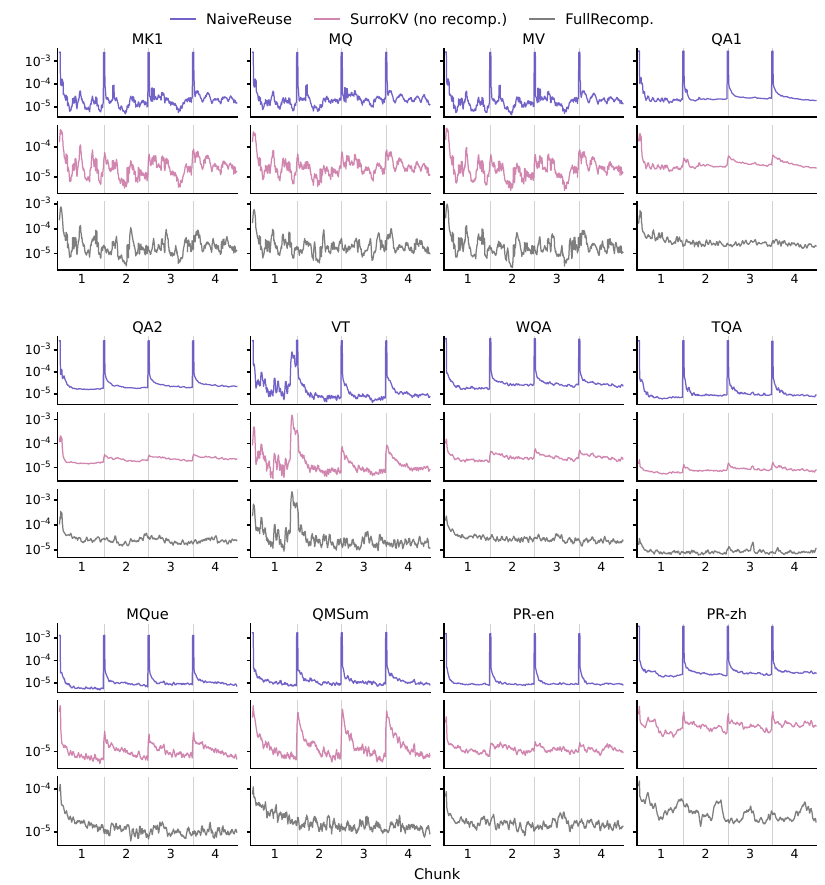}
\caption{
Query-to-context attention profiles across RULER and LongBench tasks
(Llama-3.1-8B-Instruct, 8K).
Each group represents a task, with separate rows for
different cache construction methods.
Attention is averaged over examples and smoothed
using a 16-token moving average.
Tasks are ordered as in Table~\ref{tab:main}.
HotpotQA is shown in Figure~\ref{fig:attn}.
}
\label{fig:attn_all}
\end{figure}

Figure~\ref{fig:attn_all} extends the attention analysis
in Figure~\ref{fig:attn} to RULER and LongBench tasks.
Across these tasks, independent chunk construction
exhibits pronounced attention peaks near chunk boundaries.
Surrogate-based construction substantially attenuates
these peaks, producing attention profiles that more
closely resemble those of full recomputation.

\subsection{Full Results Across Token Selectors}
\label{app:selectors}

Table~\ref{tab:con_selectors} extends
Table~\ref{tab:selectors_main} with additional
recomputation budgets.
We evaluate EPIC, CacheBlend, KVShare, and ProphetKV
using independently constructed caches and caches
constructed with a 1024-token surrogate prefix,
while keeping their online procedures unchanged.
The results provide a more detailed comparison
of surrogate-based construction across token
selection strategies.

\begin{table}[t]
\centering
\caption{
Detailed results across token selectors and
recomputation budgets on Llama-3.1-8B-Instruct
at 8K.
We compare independent chunk construction
with surrogate-based construction using a
1024-token prefix.
At a 0\% recomputation budget, no online
token selection or recomputation is performed.
}
\label{tab:con_selectors}
\small
\begin{tabular}{l cc cc cc cc}
\toprule
& \multicolumn{2}{c}{\textbf{EPIC}} & \multicolumn{2}{c}{\textbf{CacheBlend}} & \multicolumn{2}{c}{\textbf{KVShare}} & \multicolumn{2}{c}{\textbf{ProphetKV}} \\
\cmidrule(lr){2-3} \cmidrule(lr){4-5} \cmidrule(lr){6-7} \cmidrule(lr){8-9}
\textbf{Budget} & \textbf{Chunk} & \textbf{\ours{}} & \textbf{Chunk} & \textbf{\ours{}} & \textbf{Chunk} & \textbf{\ours{}} & \textbf{Chunk} & \textbf{\ours{}} \\
\midrule
\rowcolor{modelshade} \multicolumn{9}{c}{\textbf{RULER}} \\
0\% & 44.3 & 61.5 & 44.3 & 61.5 & 44.3 & 61.5 & 44.3 & 61.5 \\
2.5\% & 58.1 & 63.1 & 58.4 & 66.8 & 61.8 & 67.7 & 69.0 & 75.0 \\
5\% & 59.2 & 64.1 & 61.8 & 68.5 & 65.2 & 70.1 & 77.4 & 81.4 \\
7.5\% & 60.5 & 65.1 & 64.0 & 69.5 & 66.9 & 71.1 & 81.4 & 84.2 \\
10\% & 62.7 & 66.4 & 66.2 & 70.1 & 68.3 & 72.0 & 84.0 & 85.7 \\
15\% & 64.4 & 67.9 & 70.0 & 71.0 & 71.1 & 73.4 & 87.1 & 88.0 \\
20\% & 66.5 & 68.9 & 71.8 & 72.2 & 72.4 & 75.2 & 88.5 & 89.0 \\
FullRecomp. & 89.9 & 89.9 & 89.9 & 89.9 & 89.9 & 89.9 & 89.9 & 89.9 \\
\midrule
\rowcolor{modelshade} \multicolumn{9}{c}{\textbf{LongBench}} \\
0\% & 28.9 & 40.6 & 28.9 & 40.6 & 28.9 & 40.6 & 28.9 & 40.6 \\
2.5\% & 40.1 & 41.9 & 43.8 & 44.7 & 44.9 & 47.0 & 48.6 & 53.4 \\
5\% & 41.6 & 42.7 & 45.5 & 46.2 & 47.2 & 50.7 & 54.7 & 59.0 \\
7.5\% & 43.7 & 43.4 & 47.7 & 48.3 & 48.4 & 51.1 & 57.6 & 61.5 \\
10\% & 43.8 & 44.5 & 48.8 & 48.1 & 49.3 & 51.5 & 59.8 & 62.1 \\
15\% & 45.1 & 45.6 & 50.4 & 49.9 & 50.5 & 52.3 & 60.7 & 63.2 \\
20\% & 47.6 & 46.3 & 52.3 & 51.2 & 50.8 & 53.1 & 61.9 & 64.2 \\
FullRecomp. & 64.1 & 64.1 & 64.1 & 64.1 & 64.1 & 64.1 & 64.1 & 64.1 \\
\bottomrule
\end{tabular}

\end{table}

\subsection{Offline Construction Cost}
\label{app:offline-cost}

Unlike independent construction, \ours{} encodes each chunk
with a surrogate prefix. Table~\ref{tab:offline} compares
the per-chunk encoding time and peak GPU memory on a single
L40S. A 1024-token surrogate increases construction time
by 12\%--20\%.

The surrogate KV cache is computed once and reused across
chunks (90\,ms for 1024 tokens on Llama-3.1-8B-Instruct).
Since only chunk KV states are stored, the final cache
size remains unchanged. Longer prefixes increase offline
cost (20\%--34\% at 2048 tokens), with
limited additional accuracy gains beyond 1024 tokens
(Figure~\ref{fig:prefix}).

\begin{table}[t]
\centering
\small
\caption{
Offline construction time and peak GPU memory for
512-token chunks on a single L40S.
Upper: encoding time per chunk. Lower: peak GPU memory.
Parentheses indicate the ratio to independent construction.
The one-time surrogate prefill is excluded from the encoding time.
}
\label{tab:offline}
\vspace{1mm}
\setlength{\tabcolsep}{3pt}%
\begin{tabular}{l *{4}{w{c}{2.0cm}}}
\toprule
\multirow{2}{*}{\textbf{Model}} & \multicolumn{4}{c}{\textbf{Encoding time per chunk (ms)}} \\
\cmidrule(lr){2-5}
 & \textbf{None} & \textbf{512} & \textbf{1024} & \textbf{2048} \\
\midrule
Llama3.2-3B-Inst. & 23.1 & 26.0 (1.13$\times$) & 27.7 (1.20$\times$) & 31.0 (1.34$\times$) \\
Llama3.1-8B-Inst. & 48.9 & 54.0 (1.10$\times$) & 55.8 (1.14$\times$) & 60.0 (1.23$\times$) \\
Qwen2.5-14B-Inst. & 97.2 & 104.4 (1.07$\times$) & 108.7 (1.12$\times$) & 117.0 (1.20$\times$) \\
\bottomrule
\end{tabular}

\vspace{3mm}
\begin{tabular}{l *{4}{w{c}{2.0cm}}}
\toprule
\multirow{2}{*}{\textbf{Model}} & \multicolumn{4}{c}{\textbf{Peak GPU memory (GB)}} \\
\cmidrule(lr){2-5}
 & \textbf{None} & \textbf{512} & \textbf{1024} & \textbf{2048} \\
\midrule
Llama3.2-3B-Inst. & 6.53 & 6.63 (1.01$\times$) & 6.66 (1.02$\times$) & 6.79 (1.04$\times$) \\
Llama3.1-8B-Inst. & 16.20 & 16.26 (1.00$\times$) & 16.40 (1.01$\times$) & 16.48 (1.02$\times$) \\
Qwen2.5-14B-Inst. & 29.87 & 30.00 (1.00$\times$) & 30.11 (1.01$\times$) & 30.30 (1.01$\times$) \\
\bottomrule
\end{tabular}

\end{table}

\begin{revblock}

\subsection{Comparison with APE and CacheClip}
\label{app:shared-prefix}

APE~\citep{yang2025ape} and CacheClip~\citep{yang2025cacheclip} prepend
a shared prefix during chunk encoding: newline tokens for APE and a system
prompt for CacheClip. Both retain one prefix copy online to avoid
duplicating attention sinks. \ours{} instead conditions chunks on a
512/1024-token natural-language passage and discards it after encoding.

\paragraph{Setup.}
We follow Table~\ref{tab:main}, using the same RULER 8K and LongBench
examples, 512-token chunks and official metrics. We port APE from the
authors' repository with its default $T=S=0.9$ and no recomputation.
We further search $T,S\in\{0.7,0.8,0.9,1.0\}$ on two tasks outside
Table~\ref{tab:main} and select $T=0.7$, $S=0.9$, which trades RULER for LongBench accuracy on Llama-3.1-8B-Instruct
(50.7 / 42.3 versus 52.3 / 39.0 for the default). CacheClip has no public code, so we
reimplement its shared prefix, auxiliary-model token selection and
sliding-window grouping ($w=8$, $\tau=5$). We use the chat-template header
as the prefix. Selection uses
last-layer attention from Llama-3.2-1B, Qwen2.5-0.5B, Qwen3-0.6B and
MiniCPM4-0.5B for the respective model families. Its grouping discards isolated
candidates, reducing actual recomputation below the nominal budget. We therefore also adjust its nominal budgets to match the recomputation budgets of \ours{}.

\paragraph{Results.}
Table~\ref{tab:shared-prefix} compares APE and CacheClip with \ours{}, which uses a 10\% recomputation budget,
and Table~\ref{tab:cacheclip-matched} compares CacheClip at matched
recomputation ratios. \ours{} outperforms APE and CacheClip on all reported
RULER and LongBench averages and outperforms CacheClip at every matched
budget on the models in Table~\ref{tab:main}.

\begin{table}[htbp]
\centering
\small
\caption{\rev{Performance comparison with APE and CacheClip. Results are presented as
(RULER / LongBench) averages. \ours{} uses a 10\% recomputation
budget. CacheClip budgets are nominal (the nominal 15\% budget recomputes about 10\% of context tokens on the
three models of Table~\ref{tab:main}), and APE performs no recomputation. The best
results are shown in bold.}}
\label{tab:shared-prefix}
\setlength{\tabcolsep}{3pt}
\resizebox{\linewidth}{!}{%
\begin{tabular}{@{}lccccc@{}}
\toprule
\textbf{Model} & \textbf{APE} & \textbf{CacheClip (nominal 10\%)} & \textbf{CacheClip (nominal 15\%)} & \textbf{\ours{} (512)} & \textbf{\ours{} (1024)} \\
\midrule
Llama-3.2-3B & 50.4 / 29.5 & 63.9 / 32.6 & 67.7 / 31.5 & 79.8 / 37.9 & \textbf{80.5} / \textbf{39.0} \\
Llama-3.1-8B & 52.3 / 39.0 & 73.1 / 51.8 & 78.4 / 54.2 & \textbf{85.8} / 61.3 & 85.7 / \textbf{62.1} \\
Qwen2.5-14B  & 40.1 / 32.6 & 79.3 / 45.4 & 82.1 / 50.8 & 86.1 / \textbf{58.3} & \textbf{86.7} / 57.9 \\
Qwen3-8B     & 41.1 / 35.5 & 60.3 / 41.4 & 64.1 / 44.5 & 86.1 / 60.0 & \textbf{86.6} / \textbf{60.4} \\
MiniCPM4-8B  & 41.6 / 30.1 & 66.9 / 44.8 & 71.1 / 45.8 & \textbf{82.4} / \textbf{52.7} & 82.3 / 52.5 \\
\bottomrule
\end{tabular}}
\end{table}

\begin{table}[htbp]
\centering
\small
\caption{\rev{Performance comparison at approximately matched recomputation ratios.
Results are presented as RULER and LongBench averages. CacheClip's nominal
budgets of 9\%, 15\% and 20\% yield measured recomputation ratios of
4.7--5.2\%, 10.1--10.8\% and 15.3--16.0\%, respectively.}}
\label{tab:cacheclip-matched}
\setlength{\tabcolsep}{4pt}
\begin{tabular}{@{}llcccccc@{}}
\toprule
& & \multicolumn{3}{c}{\textbf{RULER}} & \multicolumn{3}{c}{\textbf{LongBench}} \\
\cmidrule(lr){3-5}\cmidrule(lr){6-8}
\textbf{Model} & \textbf{Method} & $\approx$5\% & $\approx$10\% & $\approx$15\% & $\approx$5\% & $\approx$10\% & $\approx$15\% \\
\midrule
\multirow{2}{*}{Llama-3.2-3B} & CacheClip & 62.7 & 67.7 & 70.7 & 32.2 & 31.5 & 32.4 \\
 & \ours{} (1024) & \textbf{78.7} & \textbf{80.5} & \textbf{81.4} & \textbf{37.9} & \textbf{39.0} & \textbf{40.4} \\
\midrule
\multirow{2}{*}{Llama-3.1-8B} & CacheClip & 71.5 & 78.4 & 80.6 & 50.8 & 54.2 & 55.7 \\
 & \ours{} (1024) & \textbf{81.4} & \textbf{85.7} & \textbf{88.0} & \textbf{59.0} & \textbf{62.1} & \textbf{63.2} \\
\midrule
\multirow{2}{*}{Qwen2.5-14B} & CacheClip & 78.0 & 82.1 & 84.0 & 44.4 & 50.8 & 55.2 \\
 & \ours{} (1024) & \textbf{84.6} & \textbf{86.7} & \textbf{87.5} & \textbf{52.9} & \textbf{57.9} & \textbf{61.0} \\
\bottomrule
\end{tabular}
\end{table}
\subsection{Retaining versus Discarding the Surrogate}
\label{app:retain}

We fix the 1024-token surrogate and vary only whether it remains online.
The retained variant places one shared copy of its KV after the
instruction prefix and before the first chunk, making it available to
online attention. Both variants use identical surrogate-conditioned chunk
caches, rotate keys to their realized positions, and use the same online recomputation method and budget, counted over context tokens only, excluding the retained
surrogate. Retention provides no consistent accuracy benefit, while
discarding generally performs better on LongBench
(Table~\ref{tab:retain}). Retention also adds surrogate KV to every request
and increases TTFT on Llama-3.1-8B-Instruct
(Table~\ref{tab:retain-ttft}; one L40S, first 100 examples of each task, one
warm-up and one timed run per example). These results support conditioning during
cache construction and discarding the surrogate to remove its online cost.

\begin{table}[htbp]
\centering
\small
\caption{\rev{Performance comparison between retaining and discarding the same
1024-token surrogate. Results are presented as RULER and LongBench averages
across recomputation budgets. 0\% denotes no online recomputation.}}
\label{tab:retain}
\setlength{\tabcolsep}{3.5pt}
\begin{tabular}{@{}llcccccccc@{}}
\toprule
& & \multicolumn{4}{c}{\textbf{RULER}} & \multicolumn{4}{c}{\textbf{LongBench}} \\
\cmidrule(lr){3-6}\cmidrule(lr){7-10}
\textbf{Model} & \textbf{Surrogate} & 0\% & 5\% & 10\% & 15\% & 0\% & 5\% & 10\% & 15\% \\
\midrule
\multirow{2}{*}{Llama-3.2-3B} & Retained & 49.4 & 77.7 & 80.6 & 81.1 & 32.0 & 34.7 & 36.1 & 36.3 \\
 & Discarded (\ours{}) & 48.2 & 78.7 & 80.5 & 81.4 & 32.6 & 37.9 & 39.0 & 40.4 \\
\midrule
\multirow{2}{*}{Llama-3.1-8B} & Retained & 61.5 & 80.4 & 85.9 & 88.0 & 41.9 & 57.6 & 60.7 & 61.8 \\
 & Discarded (\ours{}) & 61.5 & 81.4 & 85.7 & 88.0 & 40.6 & 59.0 & 62.1 & 63.2 \\
\midrule
\multirow{2}{*}{Qwen2.5-14B} & Retained & 64.3 & 84.4 & 87.0 & 87.7 & 37.9 & 53.4 & 56.8 & 60.6 \\
 & Discarded (\ours{}) & 64.6 & 84.6 & 86.7 & 87.5 & 38.0 & 52.9 & 57.9 & 61.0 \\
\bottomrule
\end{tabular}
\end{table}

\begin{table}[htbp]
\centering
\small
\caption{\rev{Performance comparison between retaining and discarding the surrogate on
Llama-3.1-8B-Instruct. Results are presented as TTFT (s), the
retained/discarded TTFT ratio, and token-selection overlap. TTFT covers
scoring, token selection and recomputation; overlap is the fraction of
selected tokens common to both variants.}}
\label{tab:retain-ttft}
\setlength{\tabcolsep}{5pt}
\begin{tabular}{@{}llcccc@{}}
\toprule
\textbf{Data} & \textbf{Budget} & \textbf{Discarded (s)} & \textbf{Retained (s)} & \textbf{Ratio} & \textbf{Overlap} \\
\midrule
RULER 8K  & 5\%  & 0.124 & 0.132 & 1.06$\times$ & 98.4\% \\
RULER 8K  & 10\% & 0.171 & 0.181 & 1.06$\times$ & 98.4\% \\
RULER 8K  & 15\% & 0.217 & 0.230 & 1.06$\times$ & 98.5\% \\
LongBench & 5\%  & 0.318 & 0.338 & 1.06$\times$ & 98.5\% \\
LongBench & 10\% & 0.403 & 0.426 & 1.06$\times$ & 98.5\% \\
LongBench & 15\% & 0.489 & 0.516 & 1.05$\times$ & 98.5\% \\
\bottomrule
\end{tabular}
\end{table}
\subsection{Attention Sinks}
\label{app:sink}

APE and CacheClip-style prefixes suppress repeated attention sinks at
chunk boundaries. Without recomputation, the CacheClip-style prefix
improves over naive reuse, but \ours{} achieves higher RULER accuracy on
most models (Table~\ref{tab:norecomp}). We diagnose attention on
Llama-3.1-8B-Instruct using 100 examples from the 13 tasks, without
recomputation, with aligned key positions and no prefix keys beyond those
in the request. We measure attention from the last prompt token, which
predicts the first answer token, averaging over heads and layers.
``Own'' uses each construction's online forward pass. ``Fixed'' starts
from full prefill and replaces only the chunk keys with each
construction's cached keys, so the queries and all other keys are
identical across constructions. The CacheClip-style prefix and \ours{} both suppress repeated attention
sinks (Table~\ref{tab:sink}). After masking the first four tokens
of each chunk and renormalizing, \ours{} yields lower KL divergence from full-prefill attention than the
CacheClip-style prefix under both query settings, with bootstrap intervals supporting the
difference. Thus, \ours{} also improves routing over non-boundary tokens,
consistent with Theorem~\ref{thm:exact-routing}.

\begin{table}[htbp]
\centering
\small
\caption{\rev{Performance comparison without online recomputation. Results are
presented as (RULER / LongBench) averages. CacheClip-style denotes chunks
encoded after the chat-template header, with one copy of the header kept
online.}}
\label{tab:norecomp}
\setlength{\tabcolsep}{4pt}
\begin{tabular}{@{}lccccc@{}}
\toprule
\textbf{Model} & \textbf{Naive reuse} & \textbf{APE} & \textbf{CacheClip-style} & \textbf{\ours{} (512)} & \textbf{\ours{} (1024)} \\
\midrule
Llama-3.2-3B & 23.5 / 13.1 & 50.4 / 29.5 & \textbf{51.3} / 26.7 & 47.3 / 28.8 & 48.2 / \textbf{32.6} \\
Llama-3.1-8B & 44.3 / 28.9 & 52.3 / 39.0 & 55.1 / 40.9 & 60.9 / \textbf{41.5} & \textbf{61.5} / 40.6 \\
Qwen2.5-14B  & 47.6 / 17.2 & 40.1 / 32.6 & 55.0 / 35.0 & 61.1 / 37.2 & \textbf{64.6} / \textbf{38.0} \\
Qwen3-8B     & 46.2 / 30.0 & 41.1 / 35.5 & 52.0 / 37.7 & 61.8 / 44.9 & \textbf{63.6} / \textbf{45.9} \\
MiniCPM4-8B  & 36.8 / 31.0 & 41.6 / 30.1 & 44.3 / 33.7 & \textbf{50.9} / \textbf{34.7} & 50.6 / 34.6 \\
\bottomrule
\end{tabular}
\end{table}

\begin{table}[htbp]
\centering
\small
\caption{\rev{Attention-sink diagnosis on Llama-3.1-8B-Instruct without
recomputation. First-4 attention is the attention mass on the first four
tokens of every chunk; KL is $\mathrm{KL}(a_{\mathrm{full}}\Vert a)$ of the
last prompt token; the masked KL removes the first four tokens of every
chunk and renormalizes.}}
\label{tab:sink}
\setlength{\tabcolsep}{4pt}
\begin{tabular}{@{}llcccc@{}}
\toprule
\textbf{Queries} & \textbf{Quantity} & \textbf{Full prefill} & \textbf{Naive reuse} & \textbf{CacheClip-style} & \textbf{\ours{}} \\
\midrule
Own   & First-4 attention     & 0.002 & 0.522 & 0.014 & \textbf{0.005} \\
Own   & KL                    & 0     & 1.941 & 0.296 & \textbf{0.222} \\
Own   & KL, first 4 masked    & 0     & 0.988 & 0.281 & \textbf{0.216} \\
Fixed & First-4 attention     & 0.002 & 0.791 & 0.015 & \textbf{0.006} \\
Fixed & KL                    & 0     & 2.178 & 0.196 & \textbf{0.159} \\
Fixed & KL, first 4 masked    & 0     & 0.229 & 0.181 & \textbf{0.153} \\
\bottomrule
\end{tabular}
\end{table}
\subsection{Newer Architectures}
\label{app:new-arch}

\paragraph{Qwen3-8B.} We evaluate Qwen3-8B~\citep{yang2025qwen3} with
thinking disabled and the same tasks, methods and settings as
Table~\ref{tab:main}. \ours{} is the most accurate reuse method at every
budget (Table~\ref{tab:newarch-budget}).

\paragraph{Native sparse attention (MiniCPM4-8B).} MiniCPM4-8B~\citep{minicpm4}
uses trainable sparse attention (InfLLM v2), retaining per-token KV and
attending to 96 selected blocks per query. We force sparse attention for
all inputs, including every forward pass and selection score. \ours{} is the most accurate reuse method at every budget at
8K (Table~\ref{tab:newarch-budget}) and on RULER at 16K and 32K
(Table~\ref{tab:minicpm-long}).

\paragraph{Hybrid linear/full attention (Qwen3.5-35B-A3B).} Qwen3.5-35B-A3B
is a mixture-of-experts model with 30 Gated DeltaNet linear-attention
layers and 10 full-attention layers; we disable thinking. We use the
open-source SGLang implementation of HYPIC~\citep{liu2026hypic}, which
stores per-chunk state transitions for linear layers, composes them in
order online, and stores per-token KV for full-attention layers.
\ours{} changes only offline construction: encoding each chunk after the
1024-token surrogate conditions both its transition and KV, after which
the surrogate is discarded. Online recomputation follows HYPIC, using a
fixed fraction of tokens at each chunk's start rather than query-based
selection. Surrogate conditioning substantially improves LongBench accuracy
(Table~\ref{tab:qwen35}). Our theory in Section~\ref{sec:theory} covers softmax attention; these
results extend the empirical evidence to a hybrid model, and a formal
analysis of linear-attention transitions is left to future work.

\begin{table}[htbp]
\centering
\small
\caption{\rev{Performance comparison on Qwen3-8B and MiniCPM4-8B across recomputation
budgets. Results are presented as (RULER 8K / LongBench) averages; CacheClip
budgets are nominal. Full recomputation scores 89.1 / 64.3 (Qwen3-8B) and
85.5 / 57.6 (MiniCPM4-8B).}}
\label{tab:newarch-budget}
\setlength{\tabcolsep}{3.5pt}
\resizebox{\linewidth}{!}{%
\begin{tabular}{@{}lcccccc@{}}
\toprule
& \multicolumn{3}{c}{\textbf{Qwen3-8B}} & \multicolumn{3}{c}{\textbf{MiniCPM4-8B}} \\
\cmidrule(lr){2-4}\cmidrule(lr){5-7}
\textbf{Method} & 5\% & 10\% & 15\% & 5\% & 10\% & 15\% \\
\midrule
EPIC       & 58.2 / 45.5 & 58.4 / 47.1 & 60.1 / 49.2 & 45.9 / 34.5 & 50.9 / 35.7 & 56.9 / 36.3 \\
CacheBlend & 59.0 / 50.0 & 62.7 / 50.9 & 65.5 / 51.9 & 49.8 / 36.2 & 54.7 / 38.0 & 58.9 / 38.4 \\
KVShare    & 59.9 / 45.8 & 66.1 / 51.0 & 69.8 / 54.6 & 50.2 / 38.4 & 57.5 / 40.6 & 61.2 / 41.4 \\
CacheClip  & 56.9 / 38.8 & 60.3 / 41.4 & 64.1 / 44.5 & 56.8 / 41.1 & 66.9 / 44.8 & 71.1 / 45.8 \\
ProphetKV  & 75.8 / 54.8 & 82.5 / 58.3 & 84.5 / 59.3 & 64.0 / 44.7 & 71.9 / 49.0 & 76.2 / 50.8 \\
\ours{} (512)  & 82.7 / 57.0 & 86.1 / 60.0 & \textbf{88.0} / 61.4 & 77.7 / 50.0 & \textbf{82.4} / \textbf{52.7} & 83.3 / \textbf{54.0} \\
\ours{} (1024) & \textbf{84.1} / \textbf{58.7} & \textbf{86.6} / \textbf{60.4} & 87.7 / \textbf{61.5} & \textbf{77.8} / \textbf{50.6} & 82.3 / 52.5 & \textbf{83.6} / \textbf{54.0} \\
\bottomrule
\end{tabular}}
\end{table}

\begin{table}[htbp]
\centering
\small
\caption{\rev{Performance comparison on MiniCPM4-8B at longer contexts. Results are
presented as RULER averages at 16K and 32K; CacheClip budgets are nominal.
Full recomputation scores 83.9 (16K) and 77.8 (32K).}}
\label{tab:minicpm-long}
\setlength{\tabcolsep}{4pt}
\begin{tabular}{@{}lcccccc@{}}
\toprule
& \multicolumn{3}{c}{\textbf{16K}} & \multicolumn{3}{c}{\textbf{32K}} \\
\cmidrule(lr){2-4}\cmidrule(lr){5-7}
\textbf{Method} & 5\% & 10\% & 15\% & 5\% & 10\% & 15\% \\
\midrule
EPIC       & 36.6 & 40.4 & 43.4 & 27.1 & 28.6 & 30.6 \\
CacheBlend & 38.5 & 41.8 & 44.7 & 28.1 & 30.4 & 31.9 \\
KVShare    & 38.0 & 45.1 & 49.7 & 25.6 & 32.0 & 37.0 \\
CacheClip  & 40.5 & 46.2 & 49.9 & 29.4 & 34.7 & 37.5 \\
ProphetKV  & 49.7 & 57.4 & 63.5 & 38.4 & 42.5 & 44.3 \\
\ours{} (512)  & 74.2 & 77.3 & 79.2 & \textbf{61.3} & \textbf{65.8} & \textbf{67.6} \\
\ours{} (1024) & \textbf{75.8} & \textbf{78.5} & \textbf{80.1} & 61.2 & 64.6 & 67.1 \\
\bottomrule
\end{tabular}
\end{table}

\begin{table}[htbp]
\centering
\small
\caption{\rev{Performance comparison of HYPIC without and with surrogate conditioning on
Qwen3.5-35B-A3B. Results are presented as (RULER / LongBench) averages.
Full recomputation scores 93.1 / 72.4.}}
\label{tab:qwen35}
\setlength{\tabcolsep}{5pt}
\begin{tabular}{@{}lccc@{}}
\toprule
\textbf{Construction} & 5\% & 10\% & 15\% \\
\midrule
HYPIC (no prefix)  & 36.1 / 16.4 & 37.0 / 16.6 & 38.8 / 17.8 \\
\ours{} (1024)     & \textbf{54.5} / \textbf{44.7} & \textbf{57.4} / \textbf{45.1} & \textbf{59.1} / \textbf{46.5} \\
\bottomrule
\end{tabular}
\end{table}
\subsection{Serving in SGLang}
\label{app:serving}

We integrate \ours{} into the SGLang~\citep{zheng2024sglang}
implementation of HYPIC~\citep{liu2026hypic}, which supports
position-independent caching, and evaluate Llama-3.1-8B-Instruct on one
L40S. Full recomputation disables position-independent and prefix caching.
Naive reuse concatenates independently stored chunk caches with
re-applied RoPE and no recomputation. \ours{} stores surrogate-conditioned
chunk caches and recomputes 10\% of context tokens selected by ProphetKV.

All methods use the same tasks, page size 1 and no chunked prefill. The
default KV pool holds approximately 182K tokens. We use 16 examples per
task, 32 generated tokens, closed-loop clients, three warm-up rounds and
verified cache hits. Chunk caches reside in GPU memory, and CPU-to-GPU transfers are
excluded from TTFT. Measured separately, loading chunk caches from pinned
CPU memory takes a median of 54\,ms for one 8K request and 364\,ms for a
batch of eight.

\ours{} substantially reduces TTFT relative to full recomputation
(Table~\ref{tab:serving}). Naive reuse is faster because it performs no
recomputation, but its accuracy is substantially lower
(Table~\ref{tab:main}). Table~\ref{tab:serving-detail} reports
throughput and end-to-end latency of \ours{}.

\begin{table}[htbp]
\centering
\small
\caption{\rev{Performance comparison in SGLang on Llama-3.1-8B-Instruct. Results are
presented as (one client / highest tested concurrency), with TTFT in seconds
averaged over tasks. Speedups compare \ours{} with full recomputation.}}
\label{tab:serving}
\setlength{\tabcolsep}{4pt}
\begin{tabular}{@{}lcccc@{}}
\toprule
\textbf{Setting} & \textbf{Full prefill} & \textbf{Naive reuse} & \textbf{\ours{} (10\%)} & \textbf{Speedup vs.\ full} \\
\midrule
RULER 8K, $c=1$ / $c=8$   & 0.71 / 3.85 & 0.06 / 0.20 & 0.17 / 0.96 & 4.2$\times$ / 4.0$\times$ \\
RULER 16K, $c=1$ / $c=4$  & 1.60 / 4.81 & 0.07 / 0.19 & 0.34 / 1.12 & 4.7$\times$ / 4.3$\times$ \\
RULER 32K, $c=1$ / $c=2$  & 3.84 / 5.75 & 0.12 / 0.19 & 0.80 / 1.54 & 4.8$\times$ / 3.7$\times$ \\
LongBench, $c=1$ / $c=2$  & 1.10 / 2.17 & 0.08 / 0.12 & 0.36 / 0.66 & 3.0$\times$ / 3.3$\times$ \\
\bottomrule
\end{tabular}
\end{table}

\begin{table}[htbp]
\centering
\small
\caption{\rev{Serving metrics of \ours{} in SGLang. Peak denotes the estimated peak
KV-pool occupancy.}}
\label{tab:serving-detail}
\setlength{\tabcolsep}{4pt}
\begin{tabular}{@{}lccccc@{}}
\toprule
\textbf{Data} & $c$ & \textbf{TTFT mean / p50 / p95 (ms)} & \textbf{E2E latency (ms)} & \textbf{Requests/s} & \textbf{Peak} \\
\midrule
RULER 8K  & 1 & 166 / 166 / 173    & 861  & 1.16 & 10\% \\
RULER 8K  & 8 & 960 / 976 / 996    & 2005 & 3.99 & 72\% \\
RULER 16K & 1 & 338 / 339 / 347    & 1078 & 0.93 & 18\% \\
RULER 16K & 4 & 1123 / 1151 / 1183 & 2187 & 1.83 & 72\% \\
RULER 32K & 1 & 802 / 802 / 822    & 1634 & 0.61 & 36\% \\
RULER 32K & 2 & 1537 / 1604 / 1645 & 2637 & 0.76 & 72\% \\
LongBench & 1 & 363 / 337 / 581    & 1077 & 0.96 & 23\% \\
LongBench & 2 & 659 / 651 / 932    & 1461 & 1.46 & 41\% \\
\bottomrule
\end{tabular}
\end{table}
\subsection{Surrogate Content and Theory Quantities}
\label{app:surrogate-content}

\paragraph{Candidates and measurements.} We evaluate 17 candidate
surrogates on Llama-3.1-8B-Instruct at 8K: two passages each from HotpotQA
Wikipedia (including the paper's surrogate), other Wikipedia articles,
NASA press releases from November 2026, web pages, books, essays published
in 2026 and Python source code, plus uniformly random tokens from two
seeds and a single repeated token. No candidate shares a 16-gram with any
evaluation task. We measure the theory quantities on a disjoint
calibration set of 50 target chunks from 25 HotpotQA training requests
and 25 RULER requests generated with a different seed, with each target chunk evaluated under eight real preceding contexts. $S_{\mathrm{route}}$ measures the routing
discrepancy of Theorem~\ref{thm:exact-routing}, and $R$ measures the
construction-gap ratio of Theorem~\ref{thm:shared-effect}, both relative
to independent construction; values below 1 indicate lower routing discrepancy and a smaller
construction gap, respectively, than independent construction.

\paragraph{Results.} All prose candidates, including the paper's
surrogate, satisfy both conditions and improve both benchmarks without
recomputation (Table~\ref{tab:candidates}). Random tokens violate the gap
condition and provide little LongBench gain, whereas a repeated token violates
both conditions and causes performance to collapse. Code candidates also satisfy both conditions, with smaller margins and
mixed gains. Across candidates, both quantities
track LongBench gains (Table~\ref{tab:spearman},
Figures~\ref{fig:theory-gain} and~\ref{fig:gap-plane}).
Text published after the model's knowledge cutoff also provides strong
gains in the full evaluation (Table~\ref{tab:surrogate-full}). In the
length sweep (Figure~\ref{fig:length-sweep}), the prose construction-gap
ratio is lowest at an intermediate length. Longer random sequences violate the gap
condition, while the gap ratio for code grows with length, consistent
with the over-correction analysis in
Appendix~\ref{app:surrogate-properties}.

\paragraph{Selection guidance.} The diagnostics rule out unsuitable
text, such as random or repeated tokens, while all tested fluent passages
satisfy them. We therefore use one fixed, task-independent surrogate and
recommend fluent passages of 512--1024 tokens, following the length
ablation (Appendix~\ref{app:prefix}). As an additional check, a selection
rule fixed before any downstream run (the shortest configuration within
0.01 of the minimum $S_{\mathrm{route}}$) selects an 8-token essay excerpt
(Table~\ref{tab:sroute-length}), which in the full evaluation at a 10\%
budget is close to the paper's surrogate on RULER but lower on LongBench
(Table~\ref{tab:selected}).

\paragraph{From routing to the first answer token.}
We further relate routing discrepancy to the first answer token
(Proposition~\ref{prop:first-token}, Appendix~\ref{app:routing-to-answer})
on 1,200 held-out examples, 100 from each of the 12 short-answer tasks in
Table~\ref{tab:main} and none used for surrogate selection, under four
constructions at 0\% and 10\% recomputation. Consistent with the margin
criterion, the first token never changes when the full-prefill margin
$\gamma$ exceeds twice the realized logit perturbation
$\Delta=\Vert\zeta^{\mathrm{sur}}-\zeta^{\mathrm{full}}\Vert_\infty$.
Routing discrepancy also carries information beyond this margin: adding it
to a margin-based predictor of first-token changes improves AUROC at both
budgets, with 95\% bootstrap intervals excluding zero (logistic regression
with five-fold cross-validation grouped by example). As shown in
Table~\ref{tab:flip}, the paper's surrogate reduces first-token changes
relative to independent construction at both budgets.

\begin{table}[htbp]
\centering
\small
\caption{\rev{Performance comparison across surrogate candidates on
Llama-3.1-8B-Instruct. Results are presented as RULER 8K and LongBench
averages over the first 50 examples of each task, alongside the
calibration-set diagnostics $S_{\mathrm{route}}$ and $R$. 0\% denotes no
online recomputation and 10\% uses the same online recomputation as \ours. All surrogates have
1024 tokens.}}
\label{tab:candidates}
\setlength{\tabcolsep}{3pt}
\resizebox{\linewidth}{!}{%
\begin{tabular}{@{}lcccccc@{}}
\toprule
\textbf{Surrogate} & $S_{\mathrm{route}}$ & $R$ & \textbf{RULER 0\%} & \textbf{RULER 10\%} & \textbf{LongBench 0\%} & \textbf{LongBench 10\%} \\
\midrule
Independent construction & 1.000 & 1.000 & 43.7 & 85.3 & 28.3 & 57.0 \\
Wikipedia, HotpotQA (paper) & 0.087 & 0.346 & 63.0 & 86.4 & 41.3 & 60.3 \\
Wikipedia, another HotpotQA passage & 0.080 & 0.313 & 64.2 & 86.4 & 42.1 & 59.1 \\
Wikipedia, ``Plate tectonics'' & 0.086 & 0.339 & 56.5 & 89.2 & 39.3 & 58.9 \\
Wikipedia, ``Offside'' & 0.086 & 0.384 & 52.5 & 90.1 & 37.5 & 57.2 \\
News, NASA ``Moon Base'' (Nov.\ 2026) & 0.097 & 0.366 & 56.9 & 87.5 & 36.6 & 56.4 \\
News, NASA ``ESCAPADE'' (Nov.\ 2026) & 0.087 & 0.361 & 58.3 & 88.9 & 39.5 & 59.5 \\
Web, Yellowstone hot springs & 0.088 & 0.316 & 61.3 & 87.9 & 37.6 & 59.9 \\
Web, heat safety & 0.087 & 0.281 & 57.3 & 89.1 & 38.8 & 59.2 \\
Book, \emph{The Wind in the Willows} & 0.085 & 0.336 & 54.9 & 89.6 & 37.1 & 58.5 \\
Book, Franklin's autobiography & 0.086 & 0.338 & 56.0 & 88.5 & 39.2 & 59.2 \\
Essay, ``Making Startups Powerful'' (2026) & 0.079 & 0.351 & 66.0 & 89.5 & 38.8 & 57.6 \\
Essay, ``How Universities Should Prepare Founders'' (2026) & 0.080 & 0.417 & 65.1 & 89.2 & 34.1 & 58.1 \\
Python code, binary search & 0.100 & 0.613 & 50.8 & 90.8 & 34.3 & 56.9 \\
Python code, sorting & 0.102 & 0.720 & 59.7 & 91.0 & 26.2 & 56.7 \\
Random tokens, seed 1 & 0.130 & 1.903 & 61.4 & 87.7 & 28.8 & 55.2 \\
Random tokens, seed 2 & 0.126 & 1.793 & 60.9 & 88.5 & 31.2 & 56.2 \\
Repeated token ``the'' & 2.153 & 4.469 & 2.8 & 3.0 & 4.8 & 2.7 \\
\bottomrule
\end{tabular}}
\end{table}

\begin{table}[htbp]
\centering
\small
\caption{\rev{Spearman correlation between the theory quantities and the
accuracy gain over independent construction (1024-token surrogates). The 10-passage prose subset includes the Wikipedia, news, web and book
passages and excludes essays. Brackets give 95\%
bootstrap intervals.}}
\label{tab:spearman}
\setlength{\tabcolsep}{3pt}
\resizebox{\linewidth}{!}{%
\begin{tabular}{@{}llcccc@{}}
\toprule
\textbf{Quantity} & \textbf{Candidates} & \textbf{RULER 0\%} & \textbf{RULER 10\%} & \textbf{LongBench 0\%} & \textbf{LongBench 10\%} \\
\midrule
$S_{\mathrm{route}}$ & all 17 & $-0.33$ $[-0.44,-0.24]$ & $-0.27$ $[-0.42,+0.09]$ & $-0.62$ $[-0.76,-0.51]$ & $-0.53$ $[-0.67,-0.30]$ \\
$S_{\mathrm{route}}$ & 10 prose & $+0.20$ $[-0.18,+0.35]$ & $-0.25$ $[-0.52,+0.30]$ & $-0.37$ $[-0.68,+0.09]$ & $+0.21$ $[-0.39,+0.37]$ \\
$R$ & all 17 & $-0.15$ $[-0.31,-0.04]$ & $+0.04$ $[-0.21,+0.35]$ & $-0.80$ $[-0.88,-0.67]$ & $-0.82$ $[-0.87,-0.55]$ \\
$R$ & 10 prose & $-0.38$ $[-0.72,-0.16]$ & $+0.14$ $[-0.20,+0.55]$ & $-0.24$ $[-0.60,+0.14]$ & $-0.36$ $[-0.72,-0.02]$ \\
\bottomrule
\end{tabular}}
\end{table}

\begin{table}[htbp]
\centering
\small
\caption{\rev{Performance comparison across surrogates in the full evaluation on
Llama-3.1-8B-Instruct. Results are presented as (RULER / LongBench)
averages; all surrogates have 1024 tokens. The NASA press release was
published on 2 November 2026, after the knowledge cutoff of Llama-3.1
(December 2023).}}
\label{tab:surrogate-full}
\setlength{\tabcolsep}{4pt}
\begin{tabular}{@{}lcccc@{}}
\toprule
\textbf{Surrogate} & \textbf{0\%} & \textbf{5\%} & \textbf{10\%} & \textbf{15\%} \\
\midrule
None (independent) & 44.3 / 28.9 & 77.4 / 54.7 & 84.0 / 59.8 & 87.1 / 60.7 \\
Wikipedia (paper) & 61.5 / 40.6 & 81.4 / 59.0 & 85.7 / 62.1 & 88.0 / 63.2 \\
NASA (Nov.\ 2026) & 56.4 / 40.8 & 82.7 / 58.9 & 86.7 / 62.5 & 88.4 / 63.0 \\
Python code & 57.8 / 26.0 & 85.0 / 53.0 & 88.4 / 60.2 & 89.3 / 62.9 \\
Random tokens (avg.\ of 2 seeds) & 58.7 / 30.6 & 80.1 / 53.4 & 85.4 / 59.9 & 87.4 / 61.8 \\
\bottomrule
\end{tabular}
\end{table}

\begin{figure}[h]
\centering
\includegraphics[width=\linewidth]{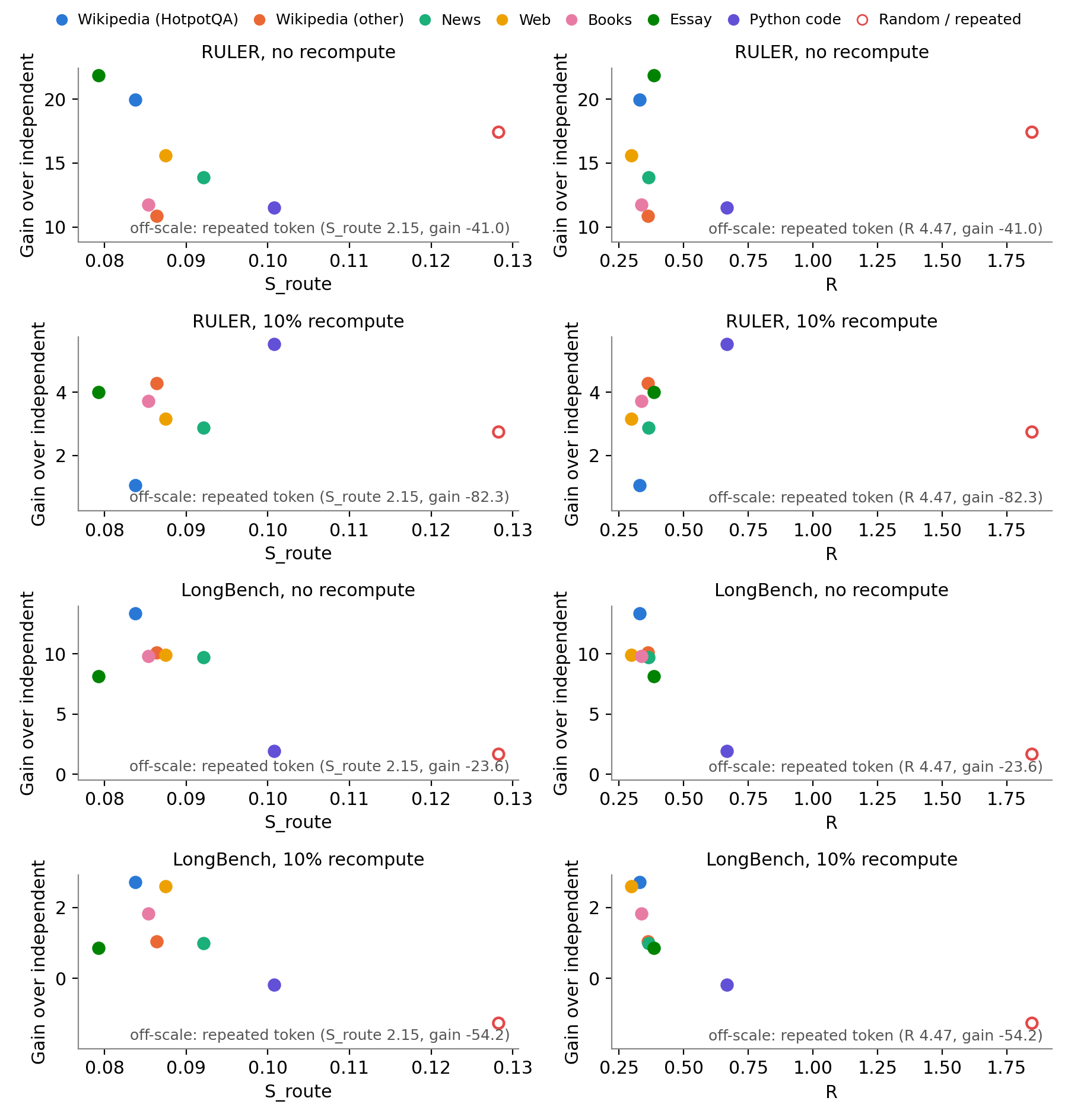}
\caption{\rev{Accuracy gain over independent construction versus
$S_{\mathrm{route}}$ (\textbf{left}) and $R$ (\textbf{right}) for the
candidate surrogates (1024 tokens; first 50 examples of each task; each
point averages the two passages of a source, or the two seeds for random
tokens). $S_{\mathrm{route}}$ represents the routing
discrepancy of Theorem~\ref{thm:exact-routing} relative to independent
construction (lower is closer to full prefill), and $R$ represents the
construction-gap ratio of Theorem~\ref{thm:shared-effect}.}}
\label{fig:theory-gain}
\end{figure}

\begin{table}[htbp]
\centering
\small
\caption{\rev{Routing-discrepancy ratio $S_{\mathrm{route}}$ of
Theorem~\ref{thm:exact-routing} across surrogate lengths on the calibration
set (Llama-3.1-8B-Instruct; first passage of each source). Values are
relative to independent construction; lower is better, and below 1
indicates an improvement.}}
\label{tab:sroute-length}
\setlength{\tabcolsep}{4pt}
\begin{tabular}{@{}lcccccc@{}}
\toprule
& \multicolumn{6}{c}{\textbf{Surrogate length (tokens)}} \\
\cmidrule(l){2-7}
\textbf{Surrogate} & \textbf{8} & \textbf{32} & \textbf{128} & \textbf{512} & \textbf{1024} & \textbf{2048} \\
\midrule
Wikipedia, HotpotQA (paper) & 0.119 & 0.085 & 0.081 & 0.087 & 0.087 & 0.091 \\
Wikipedia, ``Plate tectonics'' & 0.116 & 0.085 & 0.087 & 0.087 & 0.086 & 0.085 \\
News, NASA ``Moon Base'' & 0.117 & 0.086 & 0.087 & 0.096 & 0.097 & 0.096 \\
Web, Yellowstone hot springs & 0.122 & 0.088 & 0.086 & 0.084 & 0.088 & 0.083 \\
Book, \emph{The Wind in the Willows} & 0.110 & 0.080 & 0.086 & 0.086 & 0.085 & 0.086 \\
Essay, ``Making Startups Powerful'' & 0.086 & 0.077 & 0.078 & 0.081 & 0.079 & 0.079 \\
Python code, binary search & 0.088 & 0.083 & 0.096 & 0.102 & 0.100 & 0.101 \\
Random tokens, seed 1 & 0.122 & 0.129 & 0.129 & 0.127 & 0.130 & 0.135 \\
\bottomrule
\end{tabular}
\end{table}

\begin{table}[htbp]
\centering
\small
\caption{\rev{Performance comparison between the paper's surrogate and the surrogate
selected by the $S_{\mathrm{route}}$-based rule. Results are presented as
(RULER / LongBench) averages in the full evaluation on
Llama-3.1-8B-Instruct.}}
\label{tab:selected}
\vspace{-1mm}
\setlength{\tabcolsep}{4pt}
\begin{tabular}{@{}lcc@{}}
\toprule
\textbf{Surrogate} & \textbf{0\%} & \textbf{10\%} \\
\midrule
None (independent) & 44.3 / 28.9 & 84.0 / 59.8 \\
Wikipedia (paper), 1024 tokens & 61.5 / 40.6 & 85.7 / 62.1 \\
Essay, 8 tokens (selected by the rule) & 57.2 / 41.5 & 85.1 / 60.2 \\
\bottomrule
\end{tabular}
\end{table}

\begin{table}[htbp]
\centering
\small
\caption{\rev{First-token change rate relative to full prefill on the 1,200
held-out examples (Llama-3.1-8B-Instruct; lower is better).}}
\label{tab:flip}
\vspace{-1mm}
\setlength{\tabcolsep}{5pt}
\begin{tabular}{@{}lcccc@{}}
\toprule
\textbf{Budget} & \textbf{Independent} & \textbf{Wikipedia (paper)} & \textbf{Essay, 8 tokens} & \textbf{Repeated ``the''} \\
\midrule
0\%  & 45.2\% & 24.0\% & 30.8\% & 96.2\% \\
10\% & 12.3\% & 9.5\%  & 12.0\% & 97.3\% \\
\bottomrule
\end{tabular}
\end{table}

\begin{figure}[h]
\centering
\includegraphics[width=\linewidth]{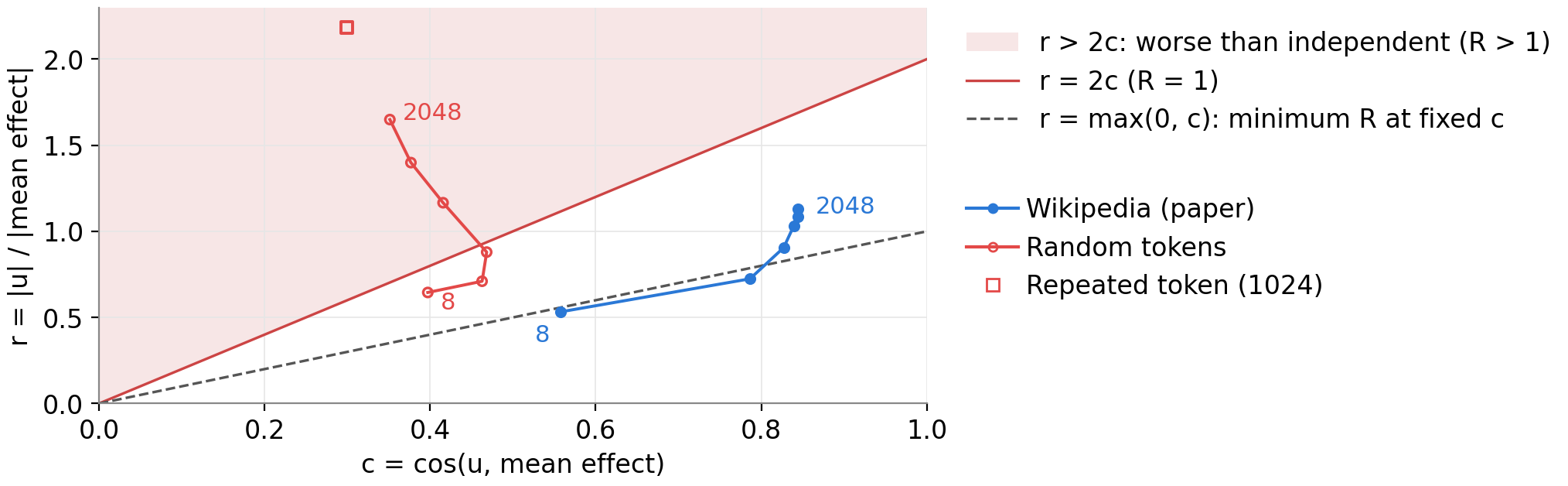}
\caption{\rev{Construction-gap plane of Theorem~\ref{thm:shared-effect} ($c$:
cosine between the surrogate effect and the mean future-context effect; $r$:
surrogate-effect norm divided by the mean future-context-effect norm). Each
line follows one passage as its length grows from 8 to 2048 tokens. The shaded region ($r>2c$) denotes
$R>1$, indicating a larger construction gap than independent construction. Other
prose sources follow nearly the same path as the paper's Wikipedia
surrogate.}}
\label{fig:gap-plane}
\end{figure}

\begin{figure}[h]
\centering
\includegraphics[width=0.9\linewidth]{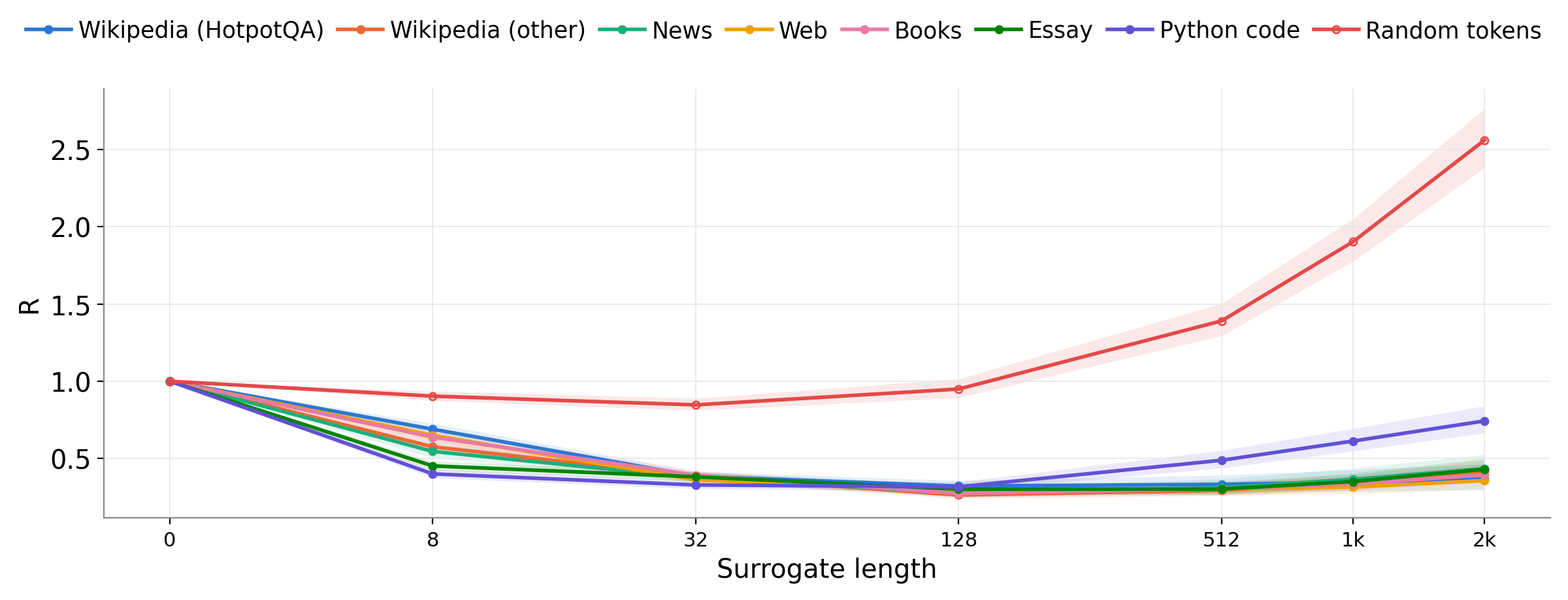}
\caption{\rev{Construction-gap ratio $R$ versus surrogate length (8 to
2048 tokens) for one candidate of each source; length 0 denotes
independent construction ($R=1$). Shaded bands show 95\% bootstrap
confidence intervals over the calibration set.}}
\label{fig:length-sweep}
\end{figure}
\end{revblock}

\clearpage

\section{Additional Theory for Surrogate-Context Cache Construction}
\label{app:theory}

For notational simplicity, any fixed mandatory model tokens are absorbed
into the baseline sequence $x$. Thus, $\emptyset$ denotes the absence
of any additional construction context. Unless stated otherwise, we
consider standard decoder-only attention with RoPE and no additional
position-dependent attention bias.

\subsection{Derivation of the First-Layer Construction Effect}
\label{app:construction-theory}

\noindent\textbf{First-layer construction effect
(Equation~(\ref{eq:construction-effect})).}
For token $i$, the change induced by construction context $c$ is
\[
    g_i(c)=o_i(c)-o_i(\emptyset)
    =\rho_i(c)\bigl(\mu_i(c)-u_i\bigr).
\]

\begin{proof}
Consider token $i$ in reusable chunk $x$. Let $\mathcal X_i$ denote
the chunk tokens causally visible to $i$, and let $\mathcal C$ denote
the preceding construction-context tokens.

Because $c$ is prepended before the entire chunk, relative positions
among chunk tokens remain unchanged. At the first attention layer,
their pairwise RoPE attention logits therefore remain unchanged.

Let $Z_{x,i}=\sum_{j\in\mathcal X_i}\exp(\ell_{ij})$ and
$Z_{c,i}=\sum_{j\in\mathcal C}\exp(\ell_{ij}(c))$. The total attention
mass assigned to the construction context is
$\rho_i(c)=Z_{c,i}/(Z_{x,i}+Z_{c,i})$. Consequently, for any
$j\in\mathcal X_i$,
\[
    a_{ij}(c)=(1-\rho_i(c))a_{ij}^{\mathrm{ind}}.
\]

Let $u_i=\sum_{j\in\mathcal X_i}a_{ij}^{\mathrm{ind}}v_j$
denote the independent chunk attention output. When $\rho_i(c)>0$,
define the attention-weighted context representation as
\[
    \mu_i(c)=\frac{1}{\rho_i(c)}
    \sum_{j\in\mathcal C}a_{ij}(c)v_j.
\]
The attention output is therefore
$o_i(c)=(1-\rho_i(c))u_i+\rho_i(c)\mu_i(c)$.
Since $o_i(\emptyset)=u_i$, we obtain
\[
    g_i(c)=o_i(c)-o_i(\emptyset)
    =\rho_i(c)\bigl(\mu_i(c)-u_i\bigr),
\]
which establishes Equation~(\ref{eq:construction-effect}).
For $c=\emptyset$, we have $\rho_i(c)=0$ and
$g_i(\emptyset)=0$, without requiring $\mu_i(\emptyset)$
to be defined.
\end{proof}

\subsection{Proof of Theorem~\ref{thm:shared-effect}}
\label{app:shared-effect-proof}

\noindent\textbf{Theorem~\ref{thm:shared-effect}
(Future-context effect decomposition).}
Let $p$ denote the realized preceding context and
$\bar g_i=\mathbb E_p[g_i(p)]$. For any fixed surrogate $s$,
\[
    \mathbb E_p\|g_i(s)-g_i(p)\|_2^2
    =
    \mathbb E_p\|g_i(p)-\bar g_i\|_2^2
    +\|g_i(s)-\bar g_i\|_2^2.
\]

\begin{proof}
Since
$g_i(s)-g_i(p)=(g_i(s)-\bar g_i)+(\bar g_i-g_i(p))$
and $\mathbb E_p[\bar g_i-g_i(p)]=0$, expanding the squared
norm gives
\[
    \mathbb E_p\|g_i(s)-g_i(p)\|_2^2
    =
    \mathbb E_p\|g_i(p)-\bar g_i\|_2^2
    +\|g_i(s)-\bar g_i\|_2^2.
\]
\end{proof}

\subsection{Additional Properties of Surrogate Conditioning}
\label{app:surrogate-properties}

\paragraph{Comparison with independent construction.}
Since $g_i(\emptyset)=0$, a surrogate has smaller expected
construction mismatch than independent construction exactly when
$\|g_i(s)-\bar g_i\|_2^2<\|\bar g_i\|_2^2$, or equivalently,
\[
    2\langle g_i(s),\bar g_i\rangle>\|g_i(s)\|_2^2.
\]
Writing $g_i(s)=\rho_i(s)w_i(s)$ with
$w_i(s)=\mu_i(s)-u_i$ shows that a necessary condition for
beneficial conditioning is
$\langle w_i(s),\bar g_i\rangle>0$.

\paragraph{Preferred construction strength.}
For a fixed nonzero direction $w$, minimizing
$\|\rho w-\bar g_i\|_2^2$ over $\rho\in[0,1]$ gives
\[
    \rho_i^\star=
    \operatorname{clip}_{[0,1]}
    \left(\frac{\langle w,\bar g_i\rangle}{\|w\|_2^2}\right).
\]
Thus, even an aligned direction generally has a finite preferred
strength.

\paragraph{Effect of surrogate length.}
Consider controlled nested prefixes
$s_1\subset s_2\subset\cdots$, where each longer prefix is formed
by adding tokens strictly before the existing prefix and reusable
chunk. Previously existing first-layer RoPE logits remain unchanged,
while each new token contributes positive unnormalized attention
mass. Therefore, $\rho_i(s_{\ell+1})>\rho_i(s_\ell)$.

Hence, surrogate length monotonically increases first-layer context
exposure under this controlled construction. If the induced direction
$w_i(s_\ell)$ remains approximately stable, increasing length primarily
increases construction strength, yielding the qualitative regime
\[
    \text{under-correction}
    \;\rightarrow\;
    \text{appropriate correction}
    \;\rightarrow\;
    \text{over-correction}.
\]
This conclusion does not imply monotonic behavior for arbitrary
prefixes, whose induced directions may also change.

\subsection{Layerwise Propagation to Reusable KV States}
\label{app:layerwise-propagation}

The preceding analysis describes the direct first-layer effect.
During cache construction, however, the preceding context remains
visible throughout the Transformer and can introduce additional
changes at later layers.

Let $H_x^\ell(c)$ denote the reusable chunk hidden states at layer
$\ell$ under context $c$, let $\mathcal T_c^\ell$ denote the
corresponding layer transformation, and define
$\Delta H^\ell(c)=H_x^\ell(c)-H_x^\ell(\emptyset)$. Then
\[
\begin{aligned}
    \Delta H^{\ell+1}(c)
    &=
    \underbrace{
        \mathcal T_c^\ell(H_x^\ell(c))
        -\mathcal T_c^\ell(H_x^\ell(\emptyset))
    }_{\text{propagated representation effect}}+
    \underbrace{
        \mathcal T_c^\ell(H_x^\ell(\emptyset))
        -\mathcal T_\emptyset^\ell(H_x^\ell(\emptyset))
    }_{\text{fresh context effect}}.
\end{aligned}
\]

Thus, later-layer changes arise from both propagation of earlier
representation differences and fresh context-dependent interactions.

For token $i$, under the standard linear key projection, the
corresponding key change in canonical chunk-local coordinates is
\[
    K_i^\ell(c)-K_i^\ell(\emptyset)
    =
    R_iW_K^\ell
    \bigl[\operatorname{Norm}(H_i^\ell(c))
    -\operatorname{Norm}(H_i^\ell(\emptyset))\bigr],
\]
where $R_i$ is the RoPE rotation at the canonical local position.
An analogous expression holds for values, without RoPE rotation.

\paragraph{Shared effects in key space.}
To compare caches obtained under different future placements, we
express their keys in the same canonical chunk-local coordinates
before request-specific positional placement.

Let $G^\ell(p)=K^\ell(p)-K^\ell(\emptyset)$ and
$\bar G^\ell=\mathbb E_p[G^\ell(p)]$. Applying the same decomposition
as Theorem~\ref{thm:shared-effect} gives
\[
    \mathbb E_p\|G^\ell(s)-G^\ell(p)\|_F^2
    =
    \mathbb E_p\|G^\ell(p)-\bar G^\ell\|_F^2
    +\|G^\ell(s)-\bar G^\ell\|_F^2.
\]
Hence, the shared-effect interpretation extends from the first-layer
representation to the reusable key cache.

\subsection{Proof of Theorem~\ref{thm:cache-routing}}
\label{app:cache-routing-proof}

\noindent\textbf{Theorem~\ref{thm:cache-routing}
(Cache-to-routing bound).}
With the query fixed to its full-prefill value, identical attention
masks and realized positions, and all non-reusable keys matching
full prefill,
\[
    \mathcal L(z^{\mathrm{sur}})
    \leq
    \frac{\|q\|_2^2}{4d}
    \|K^{\mathrm{sur}}-K^{\mathrm{full}}\|_F^2.
\]

\begin{proof}
Let $F(z)=\log\sum_j e^{z_j}$. Its gradient is
$\nabla F(z)=\operatorname{softmax}(z)$ and its Hessian is
$H(z)=\operatorname{diag}(a)-aa^\top$, where
$a=\operatorname{softmax}(z)$. The Hessian has spectral norm
at most $1/2$, so $F$ is $1/2$-smooth.

Moreover,
$D_{\mathrm{KL}}(a^{\mathrm{full}}\Vert a^{\mathrm{sur}})
=D_F(z^{\mathrm{sur}},z^{\mathrm{full}})$,
where $D_F$ is the Bregman divergence induced by $F$.
Smoothness therefore implies
\[
    \mathcal L(z^{\mathrm{sur}})
    \leq
    \frac14\|z^{\mathrm{sur}}-z^{\mathrm{full}}\|_2^2.
\]

Because the caches are placed at the same realized online positions,
$z^{\mathrm{sur}}-z^{\mathrm{full}}
=(K^{\mathrm{sur}}-K^{\mathrm{full}})q/\sqrt d$.
Using the matrix--vector norm bound,
\[
    \mathcal L(z^{\mathrm{sur}})
    \leq
    \frac14\|z^{\mathrm{sur}}-z^{\mathrm{full}}\|_2^2
    \leq
    \frac{\|q\|_2^2}{4d}
    \|K^{\mathrm{sur}}-K^{\mathrm{full}}\|_F^2.
\]

For RoPE, corresponding surrogate and full-prefill keys at the
same realized position undergo the same orthogonal rotation.
Their row-wise Euclidean distances, and therefore the Frobenius
distance between the two key matrices, are preserved.
\end{proof}

\subsection{Proof of Theorem~\ref{thm:exact-routing}}
\label{app:exact-routing-proof}

\noindent\textbf{Theorem~\ref{thm:exact-routing}
(Exact routing effect).}
Let $\Delta z^{\mathrm{sur}}=z^{\mathrm{sur}}-z^{\mathrm{ind}}$,
and define
$A^{\mathrm{sur}}=
\langle a^{\mathrm{full}}-a^{\mathrm{ind}},
\Delta z^{\mathrm{sur}}\rangle$
and
$C^{\mathrm{sur}}=
D_{\mathrm{KL}}(a^{\mathrm{ind}}\Vert a^{\mathrm{sur}})$.
Then
\[
    \mathcal L(z^{\mathrm{sur}})
    -\mathcal L(z^{\mathrm{ind}})
    =-A^{\mathrm{sur}}+C^{\mathrm{sur}}.
\]
Hence, surrogate construction improves routing if and only if
$A^{\mathrm{sur}}>C^{\mathrm{sur}}$.

\begin{proof}
Using the log-partition function $F$, the routing loss can be
written as $\mathcal L(z)=D_F(z,z^{\mathrm{full}})$.
Therefore,
\[
    \mathcal L(z^{\mathrm{sur}})
    -\mathcal L(z^{\mathrm{ind}})
    =
    F(z^{\mathrm{sur}})-F(z^{\mathrm{ind}})
    -(a^{\mathrm{full}})^\top\Delta z^{\mathrm{sur}}.
\]
By the definition of Bregman divergence, this becomes
\[
    -\left\langle
        a^{\mathrm{full}}-a^{\mathrm{ind}},
        \Delta z^{\mathrm{sur}}
    \right\rangle
    +D_F(z^{\mathrm{sur}},z^{\mathrm{ind}}).
\]
Since
$D_F(z^{\mathrm{sur}},z^{\mathrm{ind}})
=D_{\mathrm{KL}}(a^{\mathrm{ind}}\Vert a^{\mathrm{sur}})$,
we obtain Equation~(\ref{eq:exact-routing-effect}).
The routing loss therefore decreases if and only if
$A^{\mathrm{sur}}>C^{\mathrm{sur}}$.
\end{proof}

\subsection{Proof of Proposition~\ref{prop:full-alignment}}
\label{app:alignment-proof}

\noindent\textbf{Proposition~\ref{prop:full-alignment}
(Interpreting the alignment benefit).}
Let $\Delta z^{\mathrm{full}}
=z^{\mathrm{full}}-z^{\mathrm{ind}}$ and
\[
    \overline H^{\mathrm{full}}
    =
    \int_0^1 H(z^{\mathrm{ind}}+t\Delta z^{\mathrm{full}})\,dt,
\]
where $H(z)=\operatorname{diag}(a)-aa^\top$ for
$a=\operatorname{softmax}(z)$. Then
\[
    A^{\mathrm{sur}}
    =
    (\Delta z^{\mathrm{sur}})^\top
    \overline H^{\mathrm{full}}\Delta z^{\mathrm{full}}.
\]

\begin{proof}
By the fundamental theorem of calculus,
\[
    a^{\mathrm{full}}-a^{\mathrm{ind}}
    =
    \left[
        \int_0^1
        H(z^{\mathrm{ind}}+t\Delta z^{\mathrm{full}})\,dt
    \right]\Delta z^{\mathrm{full}}.
\]
Substituting this expression into the definition of
$A^{\mathrm{sur}}$ gives
\[
    A^{\mathrm{sur}}
    =
    (\Delta z^{\mathrm{sur}})^\top
    \overline H^{\mathrm{full}}\Delta z^{\mathrm{full}},
\]
which proves Proposition~\ref{prop:full-alignment}.
\end{proof}

Since $\overline H^{\mathrm{full}}\succeq0$, this expression
measures alignment between the surrogate-induced and full-prefill
logit changes in the geometry induced by softmax attention.
The alignment benefit need not be positive for an arbitrary
surrogate.

\subsection{Proof of Corollary~\ref{cor:partial-full}}
\label{app:partial-full-proof}

\noindent\textbf{Corollary~\ref{cor:partial-full}
(Partial full-prefill correction is sufficient).}
If $\Delta z^{\mathrm{sur}}=\alpha\Delta z^{\mathrm{full}}$
with $0<\alpha\leq1$, then
\[
    \mathcal L(z^{\mathrm{sur}})
    \leq
    (1-\alpha)\mathcal L(z^{\mathrm{ind}}).
\]
Thus, any nonzero partial correction along the full-prefill
direction reduces routing discrepancy whenever the initial
discrepancy is nonzero.

\begin{proof}
Under the stated condition,
$z^{\mathrm{sur}}
=(1-\alpha)z^{\mathrm{ind}}+\alpha z^{\mathrm{full}}$.
Since $\mathcal L$ is convex and
$\mathcal L(z^{\mathrm{full}})=0$,
\[
    \mathcal L(z^{\mathrm{sur}})
    \leq
    (1-\alpha)\mathcal L(z^{\mathrm{ind}})
    +\alpha\mathcal L(z^{\mathrm{full}})
    =
    (1-\alpha)\mathcal L(z^{\mathrm{ind}}).
\]
\end{proof}

\begin{revblock}
\subsection{From Routing Discrepancy to First-Token Stability}
\label{app:routing-to-answer}

Theorems~\ref{thm:cache-routing} and~\ref{thm:exact-routing}
characterize how cache construction changes attention routing, whereas
downstream accuracy depends on the generated answer. We connect the two
through a standard Lipschitz--margin argument~\citep{tsuzuku2018lipschitz},
which yields a sufficient condition for preserving the first answer token.

\paragraph{Setup.}
Fix a request $\omega$ and compare two deterministic forward passes up
to the first answer token: full prefill ($\mathrm{full}$) and
surrogate-conditioned reuse ($\mathrm{sur}$). Both use the same weights,
prompt, masks, positions and greedy decoding, so cached keys and values
affect the hidden states only through attention. Let the model have $L$
layers. Let $\mathcal I$ be a fixed set of query positions evaluated at
every layer in both passes, containing the position whose output
predicts the first answer token. For
$\bullet\in\{\mathrm{full},\mathrm{sur}\}$, let $H^{\ell,\bullet}$ stack
the hidden states of positions in $\mathcal I$ after layer
$\ell\in\{1,\dots,L\}$, with $H^{0,\bullet}$ denoting their input
embeddings. Here states are indexed by completed layers, unlike the
layer-input convention in Appendix~\ref{app:layerwise-propagation}. For layer $\ell$, query head $h$ and
position $i\in\mathcal I$, let $a^{\ell,\bullet}_{ih}$ be the attention
distribution over the keys causally visible to position $i$, and
$v^{\ell,\bullet}_{hj}$ the value vector at key $j$ (from the
associated value head under grouped-query attention). The same key
index $j$ refers to the same token position in both passes. Head sums run over
all query heads, and for each $i$, sums over $j$ run over its causally
visible keys. For layer $\ell$, define the routing KL $\kappa^{\ell}_{ih}$, the
reference value-norm bound $V^{\ell}_{\max,h}$ and the attention-weighted
value deviation $E^{\ell}_{ih}$; together they give $\delta^{\ell}$, which
bounds the Frobenius-norm difference between the two passes' projected
attention outputs (see the proof below):
\begin{align}
\kappa^{\ell}_{ih} &= D_{\mathrm{KL}}\!\left(a^{\ell,\mathrm{full}}_{ih}\,\Vert\,a^{\ell,\mathrm{sur}}_{ih}\right),
\qquad
V^{\ell}_{\max,h} = \max_j \big\|v^{\ell,\mathrm{full}}_{hj}\big\|_2,
\qquad
E^{\ell}_{ih} = \sum_j a^{\ell,\mathrm{sur}}_{ih,j}\,
\big\|v^{\ell,\mathrm{full}}_{hj}-v^{\ell,\mathrm{sur}}_{hj}\big\|_2,\\
\delta^{\ell} &= \big\|W_O^{\ell}\big\|_{2}
\Big[\textstyle\sum_{i\in\mathcal I,h}
\big(V^{\ell}_{\max,h}\sqrt{2\kappa^{\ell}_{ih}}+E^{\ell}_{ih}\big)^2\Big]^{1/2},
\end{align}
where KL uses natural logarithms, the maximum runs over all keys visible
to any position in $\mathcal I$, $W_O^{\ell}$ is the shared linear
projection of concatenated head outputs, and matrix $2$-norms are
spectral norms. Finally,
write layer $\ell$ as
$H^{\ell,\bullet}=\mathcal T^{\ell}\big(H^{\ell-1,\bullet},O^{\ell,\bullet}\big)$,
where $O^{\ell,\bullet}$ is its attention output after $W_O^{\ell}$ and
$\mathcal T^{\ell}$ the remaining computation of the layer, and let
$\zeta^{\bullet}=\phi(H^{L,\bullet})$ be the vocabulary logits of the
first answer token.

\begin{assumption}[Local Lipschitz continuity]
\label{ass:local-lipschitz}
There exist finite nonnegative constants
$\lambda_\ell,\mu_\ell,\lambda_{\mathrm{out}}$ such that, for the
corresponding layer inputs and projected attention outputs of the
full-prefill and surrogate-reuse passes,
$\|\mathcal T^{\ell}(H,O)-\mathcal T^{\ell}(H',O')\|_F\le
\lambda_\ell\|H-H'\|_F+\mu_\ell\|O-O'\|_F$, and, for their final hidden
states, $\|\phi(H)-\phi(H')\|_\infty\le \lambda_{\mathrm{out}}\|H-H'\|_F$.
\end{assumption}

\begin{proposition}[\textbf{Routing discrepancy and first-token stability}]
\label{prop:first-token}
Under Assumption~\ref{ass:local-lipschitz} and identical input
embeddings,
\begin{equation}
\big\|\zeta^{\mathrm{sur}}-\zeta^{\mathrm{full}}\big\|_\infty
\le B(\omega) := \lambda_{\mathrm{out}}\sum_{\ell=1}^{L}\mu_\ell
\Big(\prod_{k=\ell+1}^{L}\lambda_k\Big)\delta^{\ell} .
\end{equation}
Let $\hat y^{\mathrm{full}}(\omega)$ be the top first answer token under
full prefill, using a fixed deterministic tie-breaking rule, and
$\gamma(\omega)=\zeta^{\mathrm{full}}_{\hat y^{\mathrm{full}}}
-\max_{y\ne \hat y^{\mathrm{full}}}\zeta^{\mathrm{full}}_{y}$ its
margin. If $\gamma(\omega)>2B(\omega)$, then reuse produces the same
first answer token, $\hat y^{\mathrm{sur}}(\omega)=\hat y^{\mathrm{full}}(\omega)$.
Consequently, for any distribution $\mathcal D$ over requests
satisfying these assumptions,
\begin{equation}
\Pr_{\omega\sim\mathcal D}\big[\hat y^{\mathrm{sur}}(\omega)=\hat y^{\mathrm{full}}(\omega)\big]
\;\ge\;
\Pr_{\omega\sim\mathcal D}\big[\gamma(\omega)>2B(\omega)\big].
\end{equation}
\end{proposition}

\begin{proof}
Fix a layer, position and head and suppress these indices.
The attention outputs before projection satisfy
$o^{\mathrm{full}}-o^{\mathrm{sur}}
=\sum_j(a^{\mathrm{full}}_j-a^{\mathrm{sur}}_j)v^{\mathrm{full}}_j
+\sum_j a^{\mathrm{sur}}_j(v^{\mathrm{full}}_j-v^{\mathrm{sur}}_j)$,
so by the triangle inequality and Pinsker's inequality,
$\|o^{\mathrm{full}}-o^{\mathrm{sur}}\|_2
\le V_{\max}\|a^{\mathrm{full}}-a^{\mathrm{sur}}\|_1+E
\le V_{\max}\sqrt{2\kappa}+E$.
Stacking positions and heads and applying $W_O^{\ell}$ gives
$\|O^{\ell,\mathrm{full}}-O^{\ell,\mathrm{sur}}\|_F\le\delta^{\ell}$.
Unrolling Assumption~\ref{ass:local-lipschitz} over layers with
$H^{0,\mathrm{full}}=H^{0,\mathrm{sur}}$ yields the bound on the
logits. Any competitor's logit gap to $\hat y^{\mathrm{full}}$ changes
by at most $2B(\omega)$, so the argmax is unchanged when
$\gamma(\omega)>2B(\omega)$. The probability statement follows by
taking the expectation of the indicator.
\end{proof}

\paragraph{Interpretation.}
Proposition~\ref{prop:first-token} gives a sufficient condition: the first
answer token is preserved whenever the full-prefill margin exceeds twice a
bound driven by the routing ($\kappa^{\ell}_{ih}$) and value
($E^{\ell}_{ih}$) deviations. Reducing $\kappa^{\ell}_{ih}$ with the other
terms fixed can only enlarge the set of requests covered by this
condition. Its routing term is measured in the two actual passes,
including changes in queries and keys, and thus differs from the
fixed-query discrepancy $\mathcal L(z)$ of
Theorems~\ref{thm:cache-routing} and~\ref{thm:exact-routing}. The
condition concerns the first token under greedy decoding; applying it at
every decoding step along the common history, including termination,
preserves the full answer.
\end{revblock}

\subsection{Extension to Multi-Chunk RAG}
\label{app:multi-chunk}

Suppose a request contains retrieved chunks $x_1,\ldots,x_M$.
For chunk $x_m$, let $p_m$ denote its realized preceding context,
which may include instructions and previously retrieved chunks.
The construction-side analysis applies chunk-wise under the
corresponding distribution of $p_m$. These distributions may differ
with retrieval rank, preceding-context length, or chunk order.

At reuse time, the cached chunks are assembled into a global key
matrix, e.g.,
\[
    K^{\mathrm{sur}}
    =[K_1^{\mathrm{sur}};\ldots;K_M^{\mathrm{sur}}],
\]
with analogous definitions for independent and full-prefill caches.
The routing analysis then applies to the entire assembled context.

Partitioning the attention vectors and surrogate-induced logit
changes by chunk, the alignment benefit decomposes as
\[
    A^{\mathrm{sur}}
    =
    \sum_{m=1}^{M}
    \left\langle
        a_m^{\mathrm{full}}-a_m^{\mathrm{ind}},
        \Delta z_m^{\mathrm{sur}}
    \right\rangle.
\]
In contrast,
$D_{\mathrm{KL}}(a^{\mathrm{ind}}\Vert a^{\mathrm{sur}})$
remains a global quantity because all chunks share the same
softmax normalization. Thus, construction can be analyzed
chunk-wise while its routing effect remains globally coupled.

When keys outside the reusable region match full prefill,
the chunk blocks occupy disjoint rows and
\[
    \|K^{\mathrm{sur}}-K^{\mathrm{full}}\|_F^2
    =
    \sum_{m=1}^{M}
    \|K_m^{\mathrm{sur}}-K_m^{\mathrm{full}}\|_F^2.
\]
The cache-to-routing bound therefore becomes
\[
    \mathcal L(z^{\mathrm{sur}})
    \leq
    \frac{\|q\|_2^2}{4d}
    \sum_{m=1}^{M}
    \|K_m^{\mathrm{sur}}-K_m^{\mathrm{full}}\|_F^2.
\]

\newpage

\end{document}